\documentclass{article}
\usepackage{graphicx} 
\usepackage{xcolor}
\usepackage{amsmath}
\usepackage{amssymb}
\usepackage{amsthm}
\usepackage{authblk}
\usepackage{geometry}
\usepackage{subcaption}  
\usepackage{colortbl} 
\usepackage{xcolor} 
\usepackage{tikz}  
\usepackage{booktabs}
\usepackage{siunitx}
\usepackage{orcidlink}
\usepackage{multirow}
\usepackage{url}
\usepackage[ruled, noend]{algorithm2e}
\usepackage[left]{lineno}

\theoremstyle{plain}

\theoremstyle{remark}

\usepackage[
  backend=biber,
  style=numeric-comp,
  sorting=none,
  giveninits=true,
  maxnames=5,
  minnames=1,
  doi=true,
  url=true,
  isbn=false,
  sortcites=true
]{biblatex}
\DeclareNameAlias{author}{family-given}
\DeclareNameAlias{editor}{family-given}
\DeclareDelimFormat{finalnamedelim}{\addspace\&\space}

\definecolor{commentcolor}{RGB}{255, 100, 0}

\title{Learning Hamiltonian dynamics on graphs \\with unobserved nodes}

\author[1, 2, *]{Sunniva Meltzer\,\orcidlink{0009-0003-5012-9718}}
\author[1]{Sølve Eidnes\,\orcidlink{0000-0002-1002-3543}}
\author[1, 3]{Alexander Johannes Stasik\,\orcidlink{0000-0003-1646-2472}}
\affil[1]{Department of Mathematics and Cybernetics, SINTEF Digital, Norway}
\affil[2]{Department of Physics, University of Oslo, Norway}
\affil[3]{Department of Data Science, Norwegian University of Life Sciences, Norway}
\affil[*]{Corresponding author: sunniva.meltzer@sintef.no}

\date{}

\begin{document}
\maketitle

\begin{abstract}
Physics-informed machine learning is a common approach for learning dynamical physical systems from data, since incorporating domain knowledge can constrain the solution space of the model and improve long-horizon accuracy. However, many physics-informed models, including Hamiltonian neural networks, require the full state space of the system to be observed, and can only be applied to systems of the same size as they were trained on. Here, we introduce graph neural Hamiltonian ordinary differential equations (GNHODE), a framework for learning graph-structured Hamiltonian systems where some nodes are never observed. This is done by using a flexible rollout-based training procedure that allows the loss to be evaluated on observed nodes only. The initial state of the hidden nodes is either known or inferred by a separate graph neural network from a short history of the trajectories of the observed nodes. We evaluate the method on nonlinear mass–spring systems in two and three dimensions and on chaotic $n$-pendulum systems, and compare it with two graph neural ODE baselines without Hamiltonian structure. We show that our GNHODE models can generalize to different geometries, number of nodes and number of hidden variables, and that the Hamiltonian structure improves the long-horizon accuracy of the predictions.
\end{abstract}

\section{Introduction}
\label{sec:introduction}

In many real-world physical systems, machine learning (ML) can be used to automate complicated processes, detect anomalies or predict the behavior of critical components over time \cite{brunton_data-driven_2019, chandola_anomaly_2009, carvalho_systematic_2019}. However, training ML models often requires huge amounts of data, and it might be difficult, expensive or even impossible to measure and collect data on all variables of interest. 
To handle sparse or noisy data, one solution is to incorporate knowledge about the system into the model to compensate for the missing information by constraining the solution space of the model. This is the motivation for the field called physics-informed machine learning \cite{karniadakis_physics-informed_2021}. There are various methods for incorporating physical knowledge into a machine learning model, and we can generally divide them into soft-constrained models and hard-constrained models. Soft-constrained models typically add terms to the loss function that penalize violations of physical laws, as in physics-informed neural networks (PINNs) \cite{raissi_physics-informed_2019}, while hard constraints embed the prior knowledge in the model architecture itself to preserve the underlying physics by construction, as in Hamiltonian neural networks (HNNs) \cite{greydanus_hamiltonian_2019}, Lagrangian neural networks (LNNs) \cite{cranmer_lagrangian_2020} or symplectic networks (SympNets) \cite{jin_sympnets_2020}, and variants of those \cite{eidnes_pseudo-hamiltonian_2023, finzi_simplifying_2020, jin_learning_2023, hernandez_structure-preserving_2021}. 

One limitation of HNNs is that the model is trained on the derivatives of the state variables, which are often approximated through finite differences, which is a limitation for sparsely sampled or noisy data. This can be circumvented by training the model with the rollout-based procedure of a neural ordinary differential equation (neural ODE) \cite{chen_neural_2018}, but with a Hamiltonian vector field. This means that the symplectic gradient of the learned Hamiltonian is integrated forward in time and the network is trained on full trajectories rather than pointwise time derivatives \cite{chen_symplectic_2020, zhong_symplectic_2020}, which allows the trajectories to be evaluated at any point in time. 

Another limitation of HNNs is that the state variables and their derivatives must be available for all states, and thus the model cannot be trained on partially observed systems. In machine learning, \textit{partially observed} typically means irregular sampling and sparsity in time, as in \cite{kidger_neural_2020, rubanova_latent_2019, huang_learning_2020}. However, we address a more fundamental lack of observability: systems where one or more state variables are never observed, while sparsity and irregular sampling in time can still occur for the observed state variables. This has been studied by e.g.\ Ayed et al.\ \cite{ayed_learning_2019}, who learn to forecast a shallow-water flow from observations of water height only, and Ouala et al.\ \cite{ouala_learning_2020}, who treat the hidden variables as extra latent variables that are optimized per trajectory, but neither of these incorporates any physical domain knowledge. Toth et al.\ \cite{toth_hamiltonian_2020} do incorporate physical structure by learning a Hamiltonian without direct observations of positions or momenta, but they do this from sequences of images, and in an abstract phase space rather than in physical coordinates.

In our previous work on neural Hamiltonian ODE (NHODE) \cite{meltzer_learning_2026}, we introduced a general framework for learning partially observed Hamiltonian systems from data that addressed the two limitations mentioned above. This was done by training a Hamiltonian neural network using a rollout-based procedure, as for neural ODEs, and applying a mask such that the loss is evaluated over the observed state variables only. Conservation laws were also incorporated through symmetries such as translational and rotational invariance, which by Noether's theorem \cite{noether_invariante_1918} imply conservation of linear and angular momentum. This method performed well on several benchmark dynamical systems, like the three-body problem \cite{musielak_three-body_2014}, but a limitation of NHODE is that once trained, the model cannot be applied to systems of different number of particles. 
Many physical systems consist of several similar components that are described by pairwise interactions, e.g.\ masses connected in a network, molecules in a gas or charged particles, and in those cases it is desirable to have a model that can be applied to any number of components and for any different arrangement of them, where the number of unobserved components can be varied. 

Graph neural networks (GNNs) are well suited for modeling such systems. A GNN represents a system as a graph, where nodes and edges mirror its physical connectivity, and learns the interactions through per-node and per-edge functions that are shared across the graph and can therefore be applied to any number of nodes and edges \cite{battaglia_interaction_2016, battaglia_relational_2018}. This makes it possible to learn physical dynamics from small systems and then generalize to larger ones \cite{sanchez-gonzalez_learning_2020, messaoudi_symbolic_2026}. GNNs have also been combined with neural ODEs \cite{poli_graph_2019}, HNNs \cite{sanchez-gonzalez_hamiltonian_2019}, LNNs \cite{bhattoo_learning_2023} and other physical priors \cite{bishnoi_enhancing_2022}. Sharma and Fink have studied conservation of linear and angular momentum in GNNs \cite{sharma_physics-informed_2026}, and have recently shown that such a model can infer unmeasured internal forces from the observed motion of the nodes \cite{sharma_learning_2026}. Also relevant here is the work by Huang et al.\ \cite{huang_learning_2020}, who learn dynamical systems with GNNs from irregularly sampled partial observations. However, all of these works assume that every node is observed at least at some points in time. 

In this paper, we therefore extend the NHODE framework to graph-structured systems, and call the resulting model graph neural Hamiltonian ordinary differential equation (GNHODE).
To our knowledge, this is the first work that combines a physics-informed Hamiltonian graph neural network with a training procedure that allows learning systems where some nodes are never observed. We do this by first using an \textit{initial-condition GNN} to infer the initial state of the hidden nodes from a short history of the trajectories of the observed nodes, similar to the initial-condition encoding in \cite{rubanova_latent_2019, ayed_learning_2019, huang_learning_2020, meltzer_learning_2026, beintema_continuous-time_2022}. A \textit{Hamiltonian GNN} is then trained as the Hamiltonian neural network in \cite{meltzer_learning_2026}, and the loss is evaluated over observed nodes only. The hidden nodes are never directly observed, but their dynamics are learned, to the extent it is possible, through their influence on the observed nodes. 
We evaluate our GNHODE model on nonlinear mass--spring systems in two and three dimensions and on chaotic $n$-pendulum systems, with the initial states of the hidden nodes either given or inferred by the initial-condition GNN. We then evaluate the trained models on systems of different sizes and number of hidden nodes, and, for the lattice systems, different geometries. We compare our GNHODE framework with two graph neural ODE baseline methods without Hamiltonian structure.

\section{Background}
\label{sec:background}

\subsection{Neural Hamiltonian ODEs}
\label{sec:Hamiltonian_NNs}

A Hamiltonian system is a dynamical system governed by Hamilton's equations, 
\begin{equation}
    \dot{\mathbf{q}} = \nabla_{\mathbf{p}} \mathcal{H}(\mathbf{q},\mathbf{p}),
    \qquad
    \dot{\mathbf{p}} = -\nabla_{\mathbf{q}} \mathcal{H}(\mathbf{q},\mathbf{p}),
    \label{eq:Hamiltons_equations}
\end{equation}
where $\mathbf{q},\mathbf{p} \in \mathbb{R}^n$ denote the canonical position and momentum coordinates \cite{nolting_theoretical_2016}, and $\mathcal{H}: \mathbb{R}^n \times \mathbb{R}^n \rightarrow\mathbb{R}$ is the Hamiltonian, which is conserved over time and typically represents the total energy of the system. Equation \eqref{eq:Hamiltons_equations} can also be expressed as $\dot{\mathbf{x}} = S\nabla \mathcal{H}$, where $\mathbf{x} = (\mathbf{q},\mathbf{p})^\top$ is the state vector and $S = \left(\begin{smallmatrix}
    0 & I \\
    -I & 0
\end{smallmatrix}\right) \in \mathbb{R}^{2n \times 2n}$ is the canonical symplectic matrix.

A Hamiltonian neural network \cite{greydanus_hamiltonian_2019} is a model that learns a Hamiltonian $\hat{\mathcal{H}}_\theta$ for the system \eqref{eq:Hamiltons_equations} from data on $\mathbf{q}$ and $\mathbf{p}$ by optimizing the model parameters $\theta$. The network can be trained by minimizing the mean squared error between the time derivatives of the data and the vector field given by the learned Hamiltonian,
\begin{equation}
    \mathcal{L} = \frac{1}{N}\sum_{i=1}^{N} \left\lVert \dot{\mathbf{x}}(t_i) - S \nabla \hat{\mathcal{H}}_\theta(\mathbf{x}(t_i)) \right\rVert_2^2.
    \label{eq:hnn_loss_classic}
\end{equation}
Model predictions are obtained by integrating the learned system $\dot{\mathbf{x}} = S\nabla \hat{\mathcal{H}}_\theta$, which preserves the learned Hamiltonian along solution trajectories. As noted in the introduction, a challenge with this approach is that the objective function \eqref{eq:hnn_loss_classic} depends on the time derivatives of the state variables, $\dot{\mathbf{x}}(t_i)$, which might be difficult to measure directly and therefore often need to be approximated numerically. Although this might be challenging, especially for noisy data, there exist several methods to estimate the time derivatives from time series \cite{van_breugel_numerical_2020}, and the exact system residual in \eqref{eq:hnn_loss_classic} can be replaced by the residual of (high-order) integration schemes that do not rely on derivatives \cite{celledoni_learning_2025}.

A more fundamental problem with \eqref{eq:hnn_loss_classic} arises if one or more state variables are not observed at all; then $\hat{\mathcal{H}}_\theta(\mathbf{x}(t_i))$ cannot be calculated. Luckily, the neural ODE approach does not suffer from this problem, while simultaneously not depending on derivatives. There, a full trajectory is rolled out before evaluating the loss, and $\hat{\mathcal{H}}_\theta$ is evaluated on the approximated state variables. Then the unobserved variables can simply be left out of the objective function. 

Our previous work on neural Hamiltonian ODEs (NHODE) \cite{meltzer_learning_2026} combines the strengths of HNNs and neural ODEs, giving a model that can be trained on trajectories of the observed variables alone and respects Hamiltonian dynamics. The initial state of the hidden variables is assumed to be known or can be learned from a separate neural network, and the loss is evaluated on the observed variables only:
\begin{equation}
    \mathcal{L}(\theta, \phi) 
    = \frac{1}{N}\sum_{i=1}^{N} \left\| \mathbf{x}_{\mathrm{obs}}(t_i) - \left[ \textrm{ODESolve}(S\nabla \hat{\mathcal{H}}_\theta,\left(\mathbf{x}_{\mathrm{obs}}(t_0), \hat{\mathbf{x}}_{\phi,\mathrm{hid},0}\right)^{\mathsf{T}},t_0,t_{i})\right]_{\mathrm{obs}} \right \|_2^2.
    \label{eq:nhode_loss_function}
\end{equation}
Here, $\mathbf{x}_{\mathrm{obs}}$ and $\mathbf{x}_{\mathrm{hid}}$ are the observed and hidden parts of the state vector, respectively, and $\theta$ and $\phi$ are the model weights of the NHODE model and the initial condition network, respectively. The trajectories are rolled out $N$ time steps from the initial state $(\mathbf{x}_{\mathrm{obs}}(t_0), \hat{\mathbf{x}}_{\phi,\mathrm{hid},0})$ by using a numeric integrator, ODESolve, that is the approximate solution to \eqref{eq:Hamiltons_equations}, 
\begin{equation}
\textrm{ODESolve}(f_\theta,\hat{\mathbf{x}}_i,t_i,t_{i+1}) \approx \hat{\mathbf{x}}_i + \int_{t_i}^{t_{i+1}}f_\theta(\hat{\mathbf{x}}(\tau)) \, d\tau.
\label{eq:odesolve}
\end{equation}

\subsection{Graph neural networks}
\label{sec:graph_NNs}

A graph can be defined as $G = (V, E)$, where $V$ represents a set of nodes with node attributes $v_i$, and $E$ represents a set of edges with edge attributes $e_{ij}$ \cite{battaglia_relational_2018}. For example, the nodes could represent a collection of particles, where each node has the attributes position, velocity and mass, while the edges could represent springs connecting the particles, with the spring constants and rest lengths as edge attributes. Edges can be either directed or undirected, where directed means that the relation only goes one way, from a sender node to a receiver node, while undirected means that the relation goes both ways. In this work, we only consider systems with undirected edges. 

Graph neural networks learn how the nodes and edges of a graph interact. The input to the network is the graph $G$, and the network then typically performs one or more rounds of graph-to-graph computations where information is shared between neighboring nodes and edges. One of the most common ways to do this is called message passing \cite{gilmer_neural_2017}, where information is propagated through the graph by iteratively applying the same per-node and per-edge functions to send ``messages'' between neighbors. A big advantage of GNNs is that these functions are shared across all nodes and all edges, which means that the same GNN can be applied to graphs with different geometries and different numbers of nodes and edges.

The output of a GNN can be edge features, node features (e.g.\ per-node accelerations \cite{sanchez-gonzalez_learning_2020}) or a global graph feature such as the Hamiltonian \cite{sanchez-gonzalez_hamiltonian_2019}. In this work, we learn the Hamiltonian of partially observed physical systems with a graph structure by building on the NHODE \cite{meltzer_learning_2026} methodology, and call the resulting framework graph neural Hamiltonian ODE (GNHODE).

\section{Graph neural Hamiltonian ODEs}
\label{sec:graph_neural_hamiltonian_ODEs}

\begin{figure}[tbh]
    \centering
    \includegraphics[width=\linewidth]{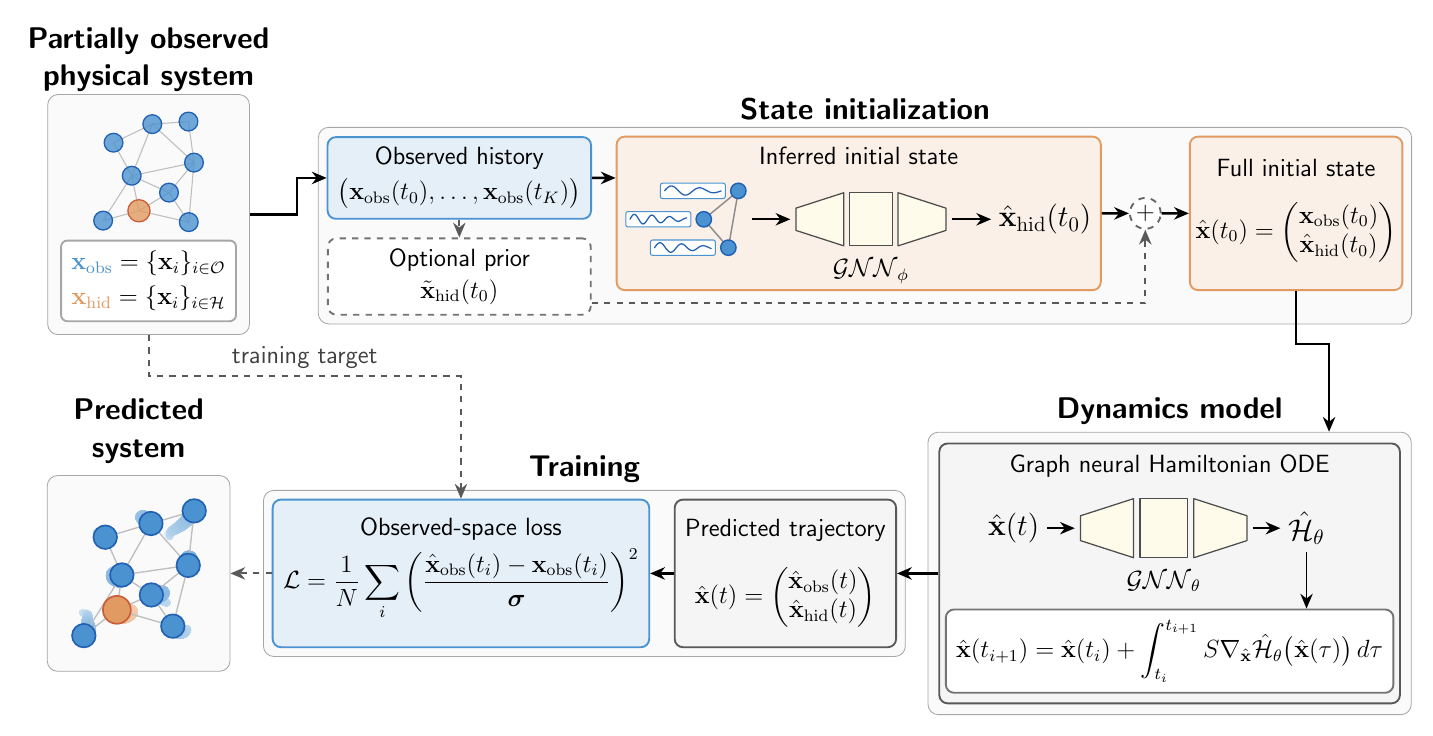}
    \caption{Schematic overview of the training pipeline for graph neural Hamiltonian ODEs. First, a history of the $K$ first observed time steps is used to infer the initial conditions of the hidden nodes via a GNN. The network either learns the hidden initial conditions directly, or as a correction to a prior guess. The full initial condition is then sent through the GNHODE model, which predicts the Hamiltonian of the system. The state at the next point in time is found through numeric integration, and then sent iteratively through the GNHODE model until a full trajectory is rolled out. The loss is finally evaluated as the normalized mean squared error over the observed components in the trajectory. The encode--process--decode structure of the GNHODE GNN and initial-condition GNN is shown in Figure \ref{fig:encode-process-decode}. Note that the initial-condition GNN has different inputs and outputs than the GNHODE model, but the same overall structure and message-passing functions.}
    \label{fig:method_figure}
\end{figure}

The general training procedure of GNHODE is presented in Figure \ref{fig:method_figure}. Here, the panel to the top left illustrates an example of a partially observed physical system, a two-dimensional lattice with one hidden node and eight observed ones. Both here and in the following, we will use the color orange to indicate unobserved nodes, and blue to indicate observed nodes in a graph.

In our model, the edge set is assumed to be known, meaning that the model knows which nodes are connected to each other. In addition, the physical system parameters such as masses, spring constants or rod lengths are assumed to be known for all nodes and edges, including the unobserved ones. By partially observed, we here mean that the state variables of the unobserved nodes are hidden. We consider both the case where these are hidden for all time steps and the case where they are hidden for all time steps apart from the initial time.

In Figure \ref{fig:method_figure}, the first step is to initialize the state of the hidden nodes. That is done by a GNN receiving a history of the first $K$ time steps of the observed nodes, and using that to predict the initial conditions of the hidden nodes, either directly or as a correction to a prior guess. This initial condition graph model consists of three parts: an encoder, a processor and a decoder, with the same overall structure as the GNHODE network described below. The resulting inferred initial conditions of the hidden nodes are then combined with the true initial conditions of the observed nodes to form a full initial state vector.

\begin{figure}[tbh]
    \centering
    \includegraphics[width=\linewidth]{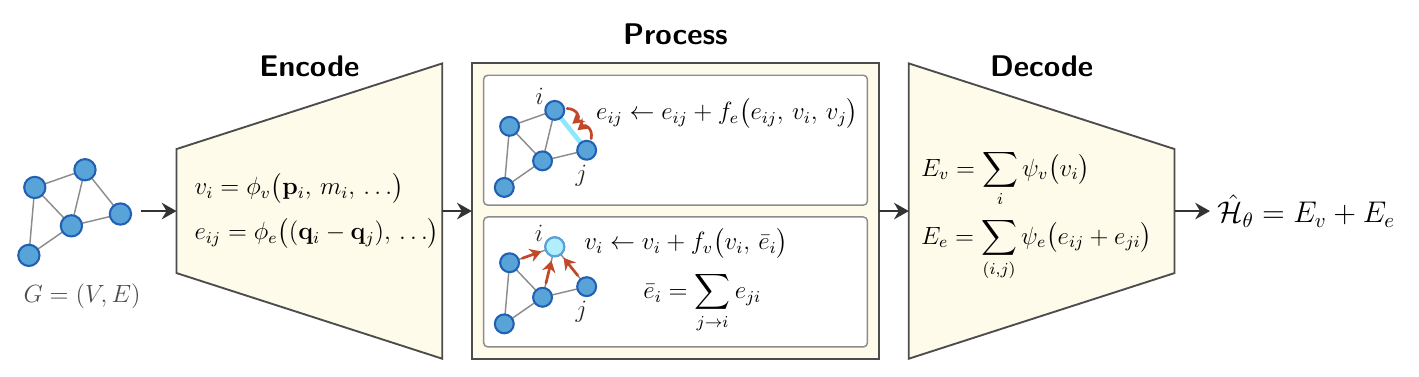}
    \caption{Schematic overview of the GNHODE network. In the encoding step, two MLPs map the physical input features to latent node attributes and edge attributes. Then, the process step has $L$ rounds of message passing, where each round involves an update of the edge attributes followed by an update of the node attributes. Finally, two decoders map the latent attributes back to physical energies for each node and edge, which are summed up to the predicted Hamiltonian.}
    \label{fig:encode-process-decode}
\end{figure}

The next step is to predict the dynamics of the system with the graph neural Hamiltonian ODE model. The detailed structure of the GNHODE network is illustrated in Figure \ref{fig:encode-process-decode} and described in detail below. Given the full initial state, a predicted trajectory is obtained by numerically integrating the vector field defined by the derivatives of $\hat{\mathcal{H}}_\theta$ (see \eqref{eq:Hamiltons_equations}), where each evaluation of the vector field requires a pass through the GNHODE model.

Finally, the loss is calculated as the normalized mean squared error (NMSE) between the true and predicted trajectories of the observed nodes:
\begin{equation}
    \mathcal{L}(\theta, \phi) = \frac{1}{N+1}\sum_{i=0}^{N}
    \left( \frac{1}{\boldsymbol{\sigma}}\left(\mathbf{x}_{\mathrm{obs}}(t_i) - \hat{\mathbf{x}}_{\mathrm{obs}}(t_i)\right) \right)^{2},
    \label{eq:gnhode-loss-function}
\end{equation}
where $\hat{\mathbf{x}}(t) = (\hat{\mathbf{x}}_{\mathrm{obs}}(t), \hat{\mathbf{x}}_{\mathrm{hid}}(t))^\top$ and
\begin{equation}
    \hat{\mathbf{x}}(t_i) = \textrm{ODESolve}\left(S\nabla \hat{\mathcal{H}}_\theta,\,
    \left(\mathbf{x}_{\mathrm{obs}}(t_0),\, \hat{\mathbf{x}}_{\phi,\mathrm{hid},0}\right)^{\mathsf{T}},\, t_0,\, t_i\right).
\end{equation}
The normalization $\boldsymbol{\sigma}$ in \eqref{eq:gnhode-loss-function} is the vector of standard deviations of the observed state variables in the training data, and the division is performed elementwise. The hidden nodes are left out of the loss function, meaning that they are only learned indirectly via their influence on the observed nodes. The main steps of the training procedure are also described in Algorithm \ref{alg:training}. In our implementation, the numerical integration step is performed using the Tsitouras 5(4) Runge--Kutta method \cite{tsitouras_rungekutta_2011}, as implemented in the \texttt{Tsit5} solver in the \texttt{diffrax} library \cite{kidger_neural_2022}, and the OptimStep is performed using the Adam optimizer \cite{kingma_adam_2014}, as implemented in the \texttt{optax} library \cite{optax-deepmind2020jax}.

\begin{algorithm}[tbh]
\caption{Training a graph neural Hamiltonian ordinary differential equation}
\KwIn{Observed trajectory $\mathbf{X}_{\mathrm{obs}} = \{\mathbf{x}_{\mathrm{obs}}(t_i)\}_{i=0}^N$, set of observed indices $\mathcal I_{\mathrm{obs}}$, number of observed time steps $K$ to infer the hidden initial condition}
\KwOut{Trained model parameters $\theta$ and, if used, encoder parameters $\phi$}

Initialize parameters $\theta$ (and $\phi$, if used) and the corresponding optimizer states $s_\theta$ (and $s_\phi$) \;
\BlankLine
\For{each training step}{
    \eIf{full initial state is known}{
        $\hat{\mathbf{x}}_0 \leftarrow \mathbf{x}(t_0)$
    }{
        $\hat{\mathbf{x}}_{\mathrm{hid},0} \leftarrow \mathcal{GNN}_\phi(\mathbf{x}_{\mathrm{obs}}(t_{0:K}))$ \\
        $\hat{\mathbf{x}}_0 \leftarrow \left(\mathbf{x}_{\mathrm{obs}}(t_{0}),\, \hat{\mathbf{x}}_{\mathrm{hid,0}}\right)$
    }
    \For{$i = 0,\dots,N-1$}{
        $\hat{\mathcal{H}}_\theta \leftarrow \mathcal{GNN}_\theta(\hat{\mathbf{x}}_i)$ \;
        
        $f_\theta \leftarrow S\nabla_{\hat{\mathbf{x}}_i} \hat{\mathcal{H}}_\theta$ \;
        $\hat{\mathbf{x}}_{i+1} \leftarrow \textrm{ODESolve}(f_\theta, \hat{\mathbf{x}}_i, t_i, t_{i+1})$ \;
    }
    $\mathcal L \leftarrow \frac{1}{N+1}\sum_{i=0}^{N}
    \frac{1}{\boldsymbol{\sigma}}\left(\hat{\mathbf{x}}_{\mathrm{obs},i}-\mathbf{x}_{\mathrm{obs}}(t_i)\right)_2^2$ \;
    $(\theta, s_\theta) \leftarrow \textrm{OptimStep}(\theta, \nabla_\theta \mathcal L, s_\theta)$ \;
    \If{encoder is used}{
        $(\phi, s_\phi) \leftarrow \textrm{OptimStep}(\phi, \nabla_\phi \mathcal L, s_\phi)$ \;
    }
}
\label{alg:training}
\end{algorithm}

Figure \ref{fig:encode-process-decode} illustrates the model architecture of GNHODE.
The encode step involves a node encoder $\phi_v$ and an edge encoder $\phi_e$ that map the physical node and edge parameters to latent feature vectors. The role of this encoding step is to provide a higher-dimensional space where the features can be updated during the processing step. During message passing, each node gets information from its neighbors and, after several rounds, also from nodes further away. The physical attributes such as position and momentum are too low-dimensional to represent this information, so the encoders instead provide a higher-dimensional latent vector where the node and edge features can be updated, before these vectors are mapped back to physical quantities.

The processing step involves, as shown in Figure \ref{fig:encode-process-decode}, one or more rounds of message passing, where each round updates the latent edge features and node features. The edge feature of an edge $e_{ij}$ connecting nodes $i$ and $j$ is first updated through an edge network $f_e$ that takes in $e_{ij}$, as well as the node features of node $i$ and $j$, $e_{ij} \leftarrow e_{ij} + f_e(e_{ij}, v_{i}, v_{j})$. Then, the node features are updated with information from all edges that are connected to each node. For a node $i$, this happens by first aggregating the features from all incoming edges $j$ into a sum, $\bar{e}_i = \sum_{j\rightarrow i} e_{ji}$, and then updating the node feature $v_i \leftarrow v_i + f_v(v_i, \bar{e}_i)$. Repeating this processing step $L$ times means that each node will get information about its $L$'th neighbor. 

Finally, the decoding layer first maps the latent node and edge features to scalar values through a node-readout network $\psi_v$ and edge-readout network $\psi_e$, and these contributions are then summed together to form the predicted Hamiltonian of the system.

\subsection{Conserved properties}
\label{sec:conserved-properties}

The GNHODE model conserves the learned total energy by construction, since its dynamics follow Hamilton's equations for a learned Hamiltonian that does not depend explicitly on time. For systems that are invariant to translations, such as the mass--spring systems, we additionally enforce conservation of the total linear momentum. This is done by letting the position coordinates enter the GNHODE model only through the relative positions $\mathbf{q}_i - \mathbf{q}_j$ of connected nodes. Shifting all nodes by the same vector then leaves the learned Hamiltonian unchanged, and by the same argument as in Proposition B.2 of \cite{meltzer_learning_2026}, this translational invariance implies that the total linear momentum is conserved. This is in accordance with Noether's theorem \cite{noether_invariante_1918}. We do not enforce conservation of the total angular momentum for the mass--spring systems although they are also invariant to rotations, but the models might still learn this conservation law approximately from data. The pendulum systems are neither translationally nor rotationally invariant, and the GNHODE model therefore only conserves the total energy for these systems.

\subsection{Identifiability of hidden states}
\label{sec:identifiability}

Since the initial-condition GNN and the GNHODE model are trained jointly and the loss is defined on the observed states only, the hidden states can only be learned up to transformations that leave the observed dynamics unchanged. As also noted by Ayed et al.~\cite{ayed_learning_2019}, the loss function does not uniquely determine how hidden states are represented; any pair of initial-condition GNN and GNHODE model that reproduces the observed dynamics would be equally good in terms of the training loss. The Hamiltonian structure of the GNHODE model requires the learned hidden state to be a pair of generalized position and momentum coordinates, but it does not guarantee that these correspond to the true coordinates of the hidden node. This is in agreement with Takens' embedding theorem, which says that under general conditions, the full state of a dynamical system can be determined from a sufficiently long history of observed states, but only up to a smooth invertible change of coordinates \cite{takens_detecting_1981}.

A simple example of such coordinate transformations is a constant offset. Let $(\tilde{\mathbf{q}}, \tilde{\mathbf{p}}) = (\mathbf{q} + \boldsymbol{\delta}_q, \mathbf{p} + \boldsymbol{\delta}_p)$, where $\boldsymbol{\delta}_q$ and $\boldsymbol{\delta}_p$ are constant vectors that are zero for the observed nodes. If the initial-condition GNN learns a hidden initial state with this offset, the GNHODE model could compensate by learning a Hamiltonian that satisfies
\begin{equation}
    \hat{\mathcal{H}}(\mathbf{q} + \boldsymbol{\delta}_q, \mathbf{p} + \boldsymbol{\delta}_p) = \mathcal{H}(\mathbf{q}, \mathbf{p}) + k
\end{equation}
for an arbitrary constant $k$. Differentiating both sides with respect to $\mathbf{p}$, and using that the offsets are constant, gives
\begin{equation}
    \frac{\partial}{\partial \mathbf{p}}\,
    \hat{\mathcal{H}}(\mathbf{q} + \boldsymbol{\delta}_q,\, \mathbf{p} + \boldsymbol{\delta}_p)
    = \frac{\partial \hat{\mathcal{H}}}{\partial \tilde{\mathbf{p}}}\bigg|_{(\tilde{\mathbf{q}},\tilde{\mathbf{p}})}
      \underbrace{\frac{\partial \tilde{\mathbf{p}}}{\partial \mathbf{p}}}_{=\,I}
    = \frac{\partial \hat{\mathcal{H}}}{\partial \tilde{\mathbf{p}}}\bigg|_{(\tilde{\mathbf{q}},\tilde{\mathbf{p}})}
    = \frac{\partial \mathcal{H}}{\partial \mathbf{p}}\bigg|_{(\mathbf{q},\mathbf{p})},
\end{equation}
and similarly for the derivatives with respect to $\mathbf{q}$. The gradients of the learned Hamiltonian at $(\tilde{\mathbf{q}}, \tilde{\mathbf{p}})$ therefore equal the gradients of the true Hamiltonian at $(\mathbf{q}, \mathbf{p})$. Hamilton's equations for the learned and the true system then give
\begin{equation}
    \frac{d\tilde{\mathbf{q}}}{dt}
    = \frac{\partial \hat{\mathcal{H}}}{\partial \tilde{\mathbf{p}}}
    = \frac{\partial \mathcal{H}}{\partial \mathbf{p}}
    = \frac{d\mathbf{q}}{dt},
    \qquad
    \frac{d\tilde{\mathbf{p}}}{dt}
    = -\frac{\partial \hat{\mathcal{H}}}{\partial \tilde{\mathbf{q}}}
    = -\frac{\partial \mathcal{H}}{\partial \mathbf{q}}
    = \frac{d\mathbf{p}}{dt}.
\end{equation}
The learned state therefore evolves at the same rate as the true state, meaning that the predicted trajectory of the hidden node has the shape of the true trajectory, but shifted by a constant. Note that the initial-condition GNN is only used to learn the initial state of the hidden nodes, so if this type of coordinate transformation is introduced, it only affects the hidden nodes, and the trajectories of the observed nodes are still reproduced exactly.

It is also important to note that the initial-condition GNN and GNHODE model are coupled through the offset they have learned together. Giving the GNHODE model the true initial conditions of the hidden node, or initial conditions from another GNN, would therefore give wrong predictions, in the same way evaluating the true Hamiltonian on a shifted coordinate system would. For the same reason, an energy error computed by evaluating the true Hamiltonian along the predicted trajectories would include any error introduced by the offset. We return to this point in the discussion of the results in Section \ref{sec:discussion}.

Constant offsets are only one example of a coordinate transformation, and in theory, any change of the hidden coordinates, e.g.\ mirroring, that preserves the form of Hamilton's equations would be allowed by the training loss. Which transformation a model ends up with, if any, depends on the architecture and the training procedure, which will also be discussed in more detail for our experiments below.

\section{Experiments and results}
\label{sec:results}

This section presents results on applying the GNHODE approach to two different dynamical systems: a nonlinear mass--spring system and an $n$-pendulum system. The mass--spring system is tested both in two dimensions (2D) and three dimensions (3D). For all experiments and all methods, we trained ten different models with different initializations (seeds), and if not otherwise stated, the presented results are the median across the ten trained models evaluated on all test initial conditions. The number of test samples for each experiment is given in Appendix \ref{sec:experimental_details}, together with other experimental details.

\subsection{Baseline models}
\label{sec:baseline_models}
We compare our GNHODE models with two graph baseline models without Hamiltonian structure. The first, which we refer to as GNODE (graph neural ODE), uses the same encode--process--decode architecture as shown in Figure \ref{fig:encode-process-decode} and the same physical node and edge features as GNHODE, but the decoder predicts the time derivative of the state of each node directly instead of an energy. Comparing GNODE with GNHODE therefore isolates the effect of the Hamiltonian structure. As in GNHODE, the GNODE model uses relative positions of the nodes in the systems with translational invariance, but since it outputs the per-node derivatives of positions and momenta, this does not imply conservation of linear momentum. 

The second baseline is the graph convolutional differential equation (GCDE) model of Poli \textit{et al.}\ \cite{poli_graph_2019}, implemented as described in the original paper. GCDE also learns the per-node vector field, but it has no physical structure and does not receive physical parameters such as masses and spring constants. Also, it operates on absolute node features for all systems, and does not use relative positions such as the two other models in the systems that are translational invariant. It therefore shows how a generic graph neural ODE model compares with our physics-informed approach. 

All models are trained on the same data and with the same general procedure, as
described in Section \ref{sec:graph_neural_hamiltonian_ODEs}, with the same initial-condition GNN to infer the initial state of the hidden nodes, and with a loss function evaluated over the observed state variables of the predicted trajectories.

\subsection{Mass--spring lattice}
\label{sec:method_mass_spring_lattice}
As a first example, we consider a nonlinear mass–spring lattice, where point masses are connected by nonlinear springs and move freely in two or three dimensions. The geometry of the lattice can be varied, which makes the system well suited for testing how the models generalize to graphs they have not been trained on. The true Hamiltonian of the system is given by
\begin{equation}
    \mathcal{H} = \sum_{i=1}^{N_{\textrm{nodes}}}  \frac{|\mathbf{p}_i|^2}{2 m_i} + \sum_{j=1}^{N_{\textrm{edges}}} \left( \frac{k_j}{2} (l_j - l_{0j})^2  +  \frac{\beta}{4} (l_j - l_{0j})^4 \right),
    \label{eq:hamiltonian-mass-spring-lattice}
\end{equation}
where $\mathbf{p}_i$ and $m_i$ are the momentum and mass of node $i$, respectively,  $k_j$, $l_j$ and $l_{0j}$ are the spring constant, spring length and rest length of edge $j$, respectively, and $\beta$ is a nonlinearity parameter, which was set to 1 in all experiments. All nodes had masses $m_i=1$, and all edges had a spring constant of 10. 
\begin{figure}[th!]
    \centering
    \includegraphics[width=\linewidth]{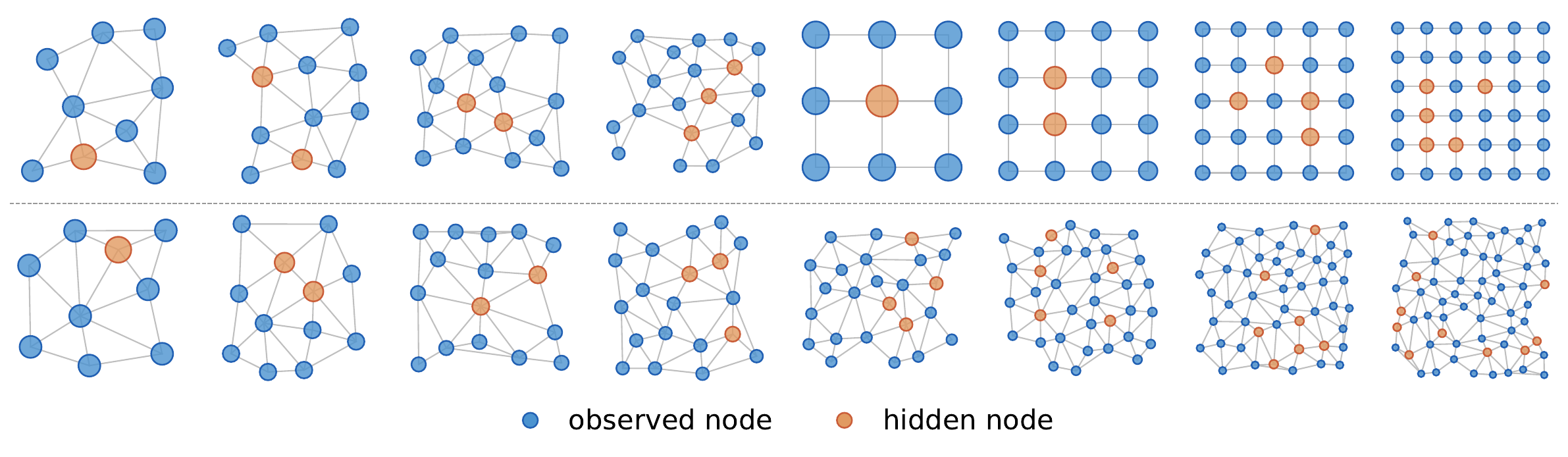}
    \caption{Gallery of train and test geometries for the two-dimensional mass--spring lattice experiments, where 15\% of the nodes are hidden during training. The top row shows a representative selection of the train geometries, while the bottom row shows the test geometries. The density of nodes is approximately the same in all cases.}
    \label{fig:gallery_train_test_geometries_2d}
\end{figure}

In the two-dimensional mass–spring lattice experiments, the model was trained on 12 different geometries, both regular and irregular. By geometry, we mean the rest configuration of a lattice: the positions of the nodes in the lowest energy state, where all spring extensions are zero, together with the springs connecting them. A representative selection is presented in Figure 3, where the top row shows training geometries and the bottom row shows the test geometries. For the irregular training lattices with 9, 12, 16 and 20 nodes, two different lattices were generated for each size, of which only one is shown in the figure.

For each training geometry, 2000 random initial conditions were sampled, giving a total of 24000 training samples. For each geometry, 15\% of the nodes were hidden during training, rounded to the nearest integer with a floor of minimum one hidden node. This was done by calculating the convex hull\footnote{The convex hull is the smallest convex shape that encloses all nodes in a graph, and can be thought of as stretching a rubber band around the graph to see which nodes the band touches.} of the rest positions of each graph, and then selecting the hidden nodes randomly among the nodes that were not lying on a face of the convex hull.

\begin{figure}[t!]
    \centering
    \includegraphics[width=\linewidth]{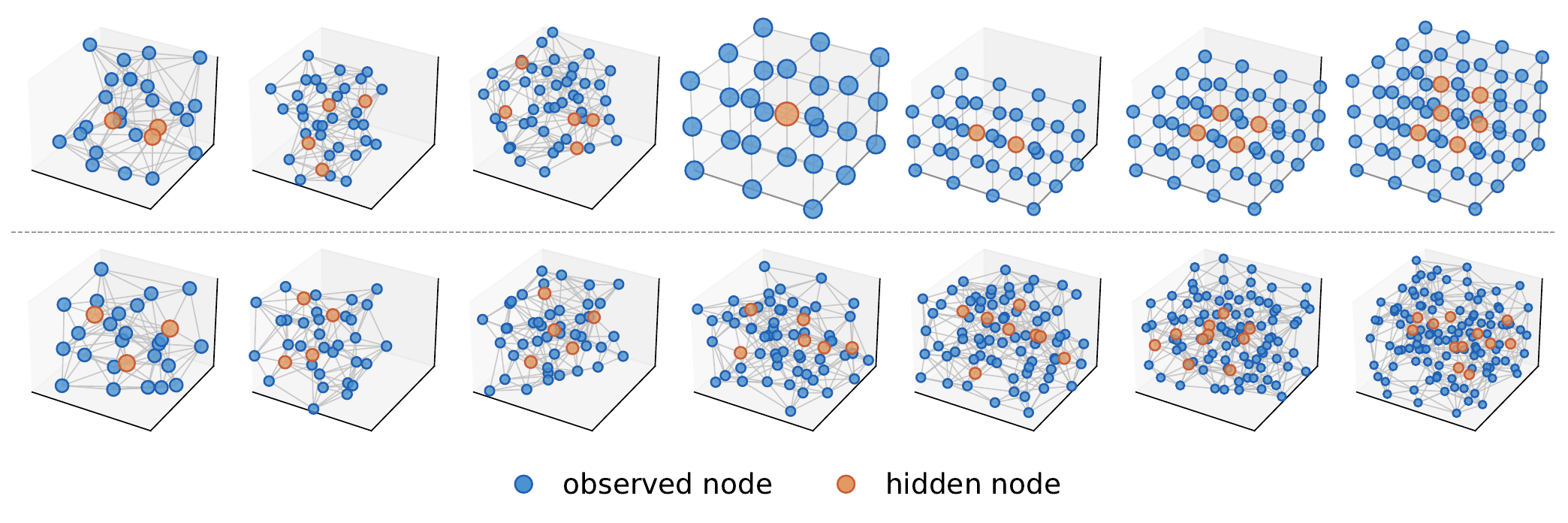}
    \caption{Gallery of train and test geometries for the three-dimensional lattice experiments, where 10\% of the nodes were hidden during training. The top row shows a representative selection of the train geometries, while the bottom row shows the test geometries. The density of nodes is approximately the same in all graphs.}
    \label{fig:gallery_train_test_geometries_3d}
\end{figure}

In the three-dimensional mass--spring lattice experiments, the model was trained on 13 different geometries, where a representative selection is presented in Figure \ref{fig:gallery_train_test_geometries_3d}. Each geometry had 2000 different random initial conditions, giving a total of 26000 training samples. In the three-dimensional experiments, 10\% of the nodes were hidden during training, and the hidden nodes were selected randomly from the nodes not lying on the convex hull of the rest positions of each graph.

For the regular grids (both in 2D and 3D), the nodes were initially arranged with a lattice spacing of 1.0, and from this the positions of all nodes were moved by adding Gaussian noise with standard deviation $\sigma=0.1$. All nodes were given initial momentum from a uniform distribution in the range $\mathcal{U}(-0.3, 0.3)$. For the irregular grids, the graphs were generated by first allocating nodes within a box using Poisson-disc sampling \cite{cook_stochastic_1986} and then connecting them using Delaunay triangulation \cite{delaunay_sur_1934}. The box size was scaled with the number of nodes so all graphs got approximately the same density of nodes. The different initial conditions were generated similarly as for the regular grids, by adding Gaussian noise with standard deviation $\sigma=0.1$ and sampling the initial momenta of each node from the uniform distribution $\mathcal{U}(-0.3, 0.3)$. All training trajectories had a length of 1 time unit over 101 time steps ($\delta t = 0.01$), and the data were split into 85\% train data and 15\% validation data. 

For the mass--spring lattice experiments, the true Hamiltonian \eqref{eq:hamiltonian-mass-spring-lattice} is separable, meaning that it can be split into a kinetic energy term depending only on $\mathbf{p}$ and a potential energy term depending only on $\mathbf{q}$ \cite{hairer_geometric_2006}. In the GNHODE models, the number of message passing rounds in the processing step was therefore set to zero to enforce that the learned Hamiltonian had the same separable form. From the encoder and decoder step, the GNHODE model then learns a Hamiltonian as the sum of an energy term depending only on node features ($\mathbf{p}$), and an energy term depending only on edge features ($\mathbf{q}$).

\begin{figure}[b!]
    \centering
    \includegraphics[width=\linewidth]{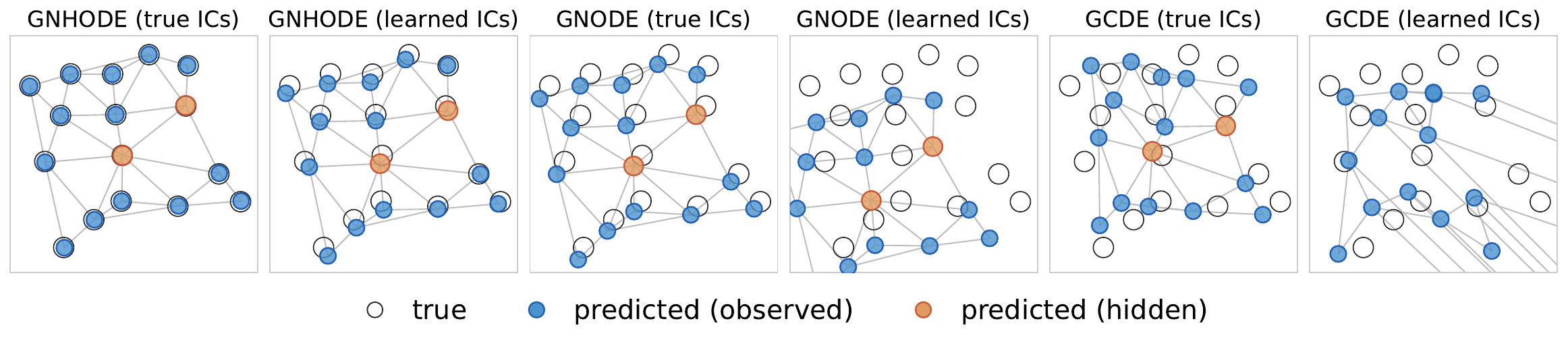}
    \caption{Snapshots of the predictions for a two-dimensional 16-node irregular lattice after a rollout of ten time units (ten times longer than the training horizon) for the GNHODE model, the GNODE model and GCDE model, trained either on true initial conditions or with an initial-condition GNN to learn the initial state of the hidden nodes.}
    \label{fig:snapshots_after_10s_2d_lattice}
\end{figure}

Figure \ref{fig:snapshots_after_10s_2d_lattice} compares the predictions of the different model types on a representative 2D test lattice of 16 nodes, of which two are hidden. The snapshots are taken after ten time units, which is ten times longer than the training window. The initial conditions in this figure were determined by sampling 100 random initial conditions and using the one corresponding to the median error for the GNHODE model with learned initial conditions (ICs).

\begin{table}[t!]
\centering
\caption{Median of the NMSEs for the two-dimensional lattice experiment for the GNHODE, GNODE and GCDE models trained either on true initial conditions or with learned initial conditions, over a short and a long time horizon. The error is split into errors over the observed nodes and errors over the unobserved nodes. The time horizon $t \in [0,1]$ corresponds to the length of the training window.}
\begin{tabular}{lcccc}
\toprule
& \multicolumn{2}{c}{$t \in [0,1]$} & \multicolumn{2}{c}{$t \in [0,10]$} \\
\cmidrule(lr){2-3} \cmidrule(lr){4-5}
Model & Observed & Unobserved & Observed & Unobserved \\
\midrule
GNHODE (true ICs) & $1.59\mathit{e-}05$ & $1.34\mathit{e-}05$ & $5.18\mathit{e-}04$ & $5.18\mathit{e-}04$ \\
GNHODE (learned ICs) & $3.55\mathit{e-}02$ & $2.87\mathit{e-}01$ & $1.99\mathit{e-}01$ & $3.15\mathit{e-}01$ \\
GNODE (true ICs) & $1.30\mathit{e-}04$ & $1.43\mathit{e-}04$ & $1.95\mathit{e-}01$ & $2.54\mathit{e-}01$ \\
GNODE (learned ICs) & $3.62\mathit{e-}02$ & $2.89\mathit{e-}01$ & $7.50\mathit{e-}01$ & $1.07\mathit{e+}00$ \\
GCDE (true ICs) & $9.73\mathit{e-}01$ & $1.00\mathit{e+}00$ & $1.58\mathit{e+}00$ & $1.65\mathit{e+}00$ \\
GCDE (learned ICs) & $1.00\mathit{e+}00$ & $6.63\mathit{e+}04$ & $7.38\mathit{e+}00$ & $6.57\mathit{e+}04$ \\
\bottomrule
\end{tabular}
\label{tab:2d-lattice-error-table}
\end{table}

\begin{figure}[b!]
    \centering
    \includegraphics[width=\linewidth]{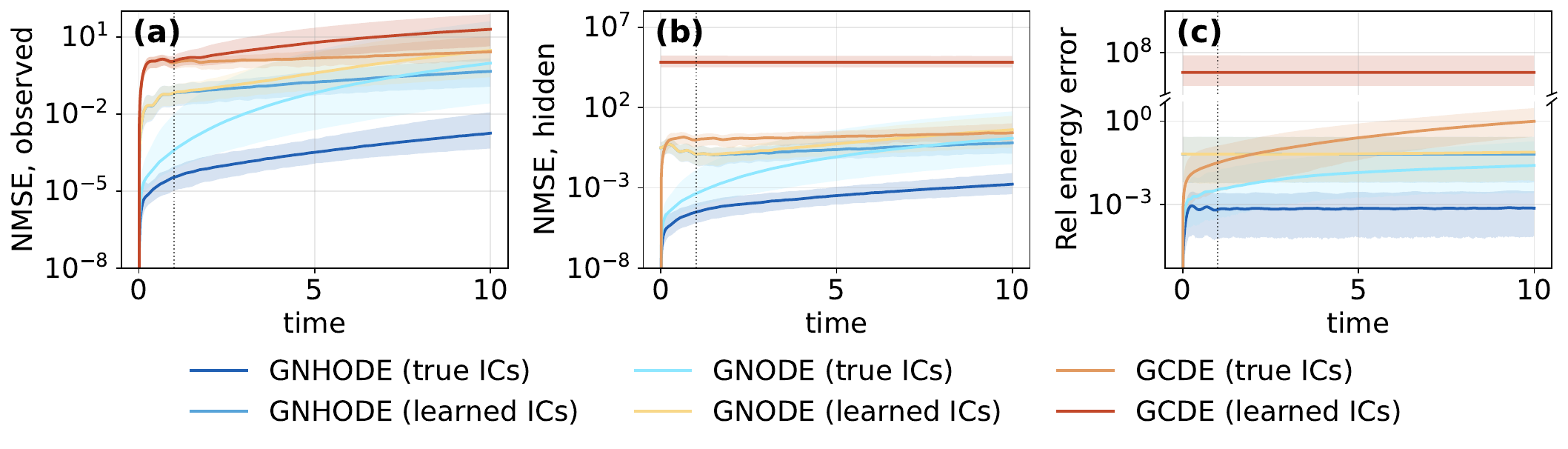}
    \caption{(a) NMSE for the observed nodes, (b) NMSE for the unobserved nodes, and (c) relative energy error over time for the three different methods GNHODE, GNODE and GCDE, each trained either with the true initial conditions or with an initial-condition GNN that learns the initial state of the hidden nodes. All three panels show the median error over 10 model seeds and 8 test geometries with 100 test initial conditions each, with a shaded band showing the 5th to 95th percentile. The dotted vertical line at $t=1$ marks the training horizon. Note the truncated $y$-axis in (c).}
    \label{fig:error_over_time_2d_lattice}
\end{figure}

Table \ref{tab:2d-lattice-error-table} presents normalized mean squared errors (NMSEs) for the mass--spring lattice experiment in 2D, where each row corresponds to a different method and the columns compare the errors of the observed nodes and the errors of the hidden nodes. The errors are reported as the median of the average error over the window length, by first finding the NMSEs for each individual trajectory over the given time span, and then taking the median of these across all test samples and training seeds (100 initial conditions $\times$ 8 test geometries $\times$ 10 training seeds, giving in total 8000 different trajectories). Normalized mean squared error here means that the squared error of each state component was first divided by the variance of that component over the test set of the given geometry, before taking the mean over all components. By state component, we here mean a position or momentum coordinate of one node, for example the x-position of node 3. The reason for this normalization is to weight the momentum coordinates and position coordinates equally, which was done in a similar way during training. With normalization, an error of 1.0 means that the model does no better than predicting the mean of each component. The short horizon $t \in [0,1]$ in Table \ref{tab:2d-lattice-error-table} corresponds to the length of the training trajectories.

Figure \ref{fig:error_over_time_2d_lattice} shows the normalized rollout errors over time and the relative energy errors as medians with 5/95 percentile bands, for both the observed and unobserved nodes. The vertical dotted line at $t=1$ indicates the training horizon. The relative energy error is the difference between the true Hamiltonian evaluated on the predicted trajectory and the true Hamiltonian evaluated on the true data, divided by the latter: $|\mathcal{H}(\hat{\mathbf{x}}_t) - \mathcal{H}(\mathbf{x}_t)|\,/\,|\mathcal{H}(\mathbf{x}_t)|$.

\begin{figure}[tbh]
    \centering
    \includegraphics[width=\linewidth]{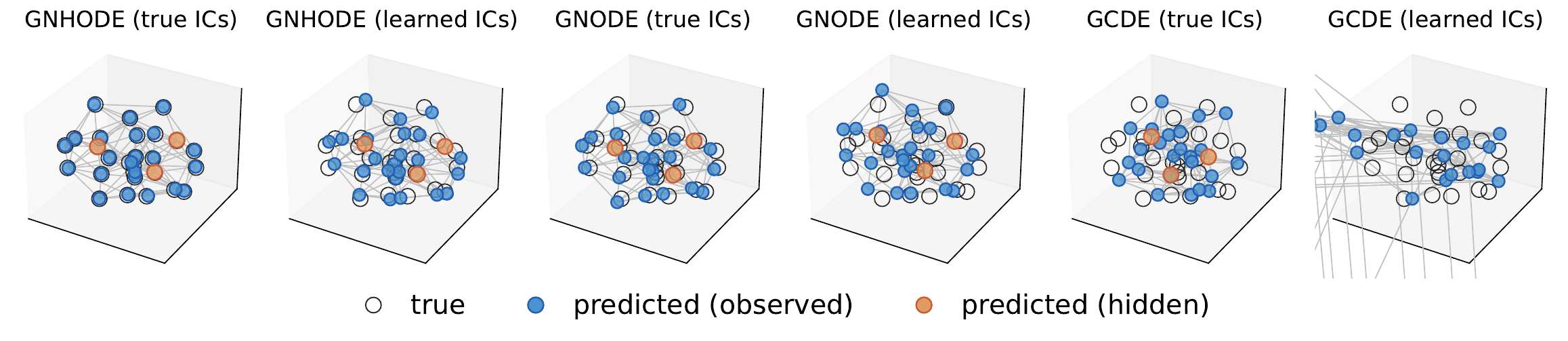}
    \caption{Snapshots of the predictions for a three-dimensional 27-node irregular lattice after a rollout of ten time units for the GNHODE model, the GNODE model and GCDE model, both with and without true initial conditions during training.}
    \label{fig:snapshots_after_10s_3d_lattice}
\end{figure}
Figure \ref{fig:snapshots_after_10s_3d_lattice} presents the model predictions for the three-dimensional lattice system, where the trained models are tested on a 27-node graph of which three nodes are hidden. The snapshots are after $t=10$ time units, and the initial condition of the trajectories corresponds to the median error for the GNHODE (learned ICs) model out of 100 test initial conditions. Note that for the 3D lattice experiments, one of the GNODE (learned ICs) model seeds did not complete training due to unstable predictions that made the ODE solver crash, so the GNODE (learned ICs) results and reported errors are based on nine model instances instead of 10. Table \ref{tab:3d-lattice-error-table} presents the median of the NMSEs for the 3D mass--spring experiments, where the errors are calculated using the same procedure as described for the 2D mass--spring results.

\begin{table}[tbh!]
\centering
\caption{Median NMSEs for the three-dimensional lattice experiment for the GNHODE, GNODE and GCDE models trained either on true or learned initial conditions for the hidden nodes, split into errors on observed and unobserved nodes. The time horizon $t \in [0,1]$ corresponds to the length of the training windows.}
\begin{tabular}{lcccc}
\toprule
& \multicolumn{2}{c}{$t \in [0,1]$} & \multicolumn{2}{c}{$t \in [0,10]$} \\
\cmidrule(lr){2-3} \cmidrule(lr){4-5}
Model & Observed & Unobserved & Observed & Unobserved \\
\midrule
GNHODE (true ICs) & $1.96\mathit{e-}05$ & $2.00\mathit{e-}05$ & $9.89\mathit{e-}04$ & $9.49\mathit{e-}04$ \\
GNHODE (learned ICs) & $2.75\mathit{e-}02$ & $3.58\mathit{e-}01$ & $2.03\mathit{e-}01$ & $2.72\mathit{e-}01$ \\
GNODE (true ICs) & $2.57\mathit{e-}04$ & $2.88\mathit{e-}04$ & $1.96\mathit{e-}01$ & $2.63\mathit{e-}01$ \\
GNODE (learned ICs) & $2.68\mathit{e-}02$ & $3.37\mathit{e-}01$ & $1.60\mathit{e+}00$ & $2.24\mathit{e+}00$ \\
GCDE (true ICs) & $9.23\mathit{e-}01$ & $1.05\mathit{e+}00$ & $1.84\mathit{e+}00$ & $2.11\mathit{e+}00$ \\
GCDE (learned ICs) & $9.51\mathit{e-}01$ & $3.72\mathit{e+}04$ & $5.53\mathit{e+}00$ & $3.72\mathit{e+}04$ \\
\bottomrule
\end{tabular}
\label{tab:3d-lattice-error-table}
\end{table}

\subsection{\textit{n}-pendulum}
\label{sec:results-n-pendulum}
As a second example, we consider the $n$-pendulum, a chain of $n$ point masses connected by rigid rods and hanging from a fixed point. The system is chaotic for $n \geq 2$ \cite{shinbrot_chaos_1992} and has a non-separable Hamiltonian, given by
\begin{equation}
    \mathcal{H}(\boldsymbol{\theta}, \mathbf{p}) = \frac{1}{2} \mathbf{p}^\top M(\boldsymbol{\theta})^{-1} \mathbf{p} + \mathcal{V}(\boldsymbol{\theta}),
    \label{eq:hamiltonian_n_pendulum}
\end{equation}
where $\boldsymbol{\theta} \in \mathbb{R}^n$ and $\mathbf{p} \in \mathbb{R}^n$ are the angles and conjugate momenta of each node, and $M(\boldsymbol{\theta}) \in \mathbb{R}^{n\times n}$ is a mass matrix where each element is given by
\begin{equation}
    M_{jk}(\boldsymbol{\theta}) = \left( \sum_{i = \max(j,k)}^n m_i \right)l_jl_k\cos(\theta_j - \theta_k).
\end{equation}
Here, $m_i$ is the mass of node $i$, $l_j$ is the length of the rod node $j$ is hanging from and $\theta_j$ is the angle of rod $j$ measured from the downward vertical. The potential energy term in \eqref{eq:hamiltonian_n_pendulum} can be expressed as
\begin{equation}
    \mathcal{V}(\boldsymbol{\theta}) = - g\sum_{j=1}^n \left( \sum_{i = j}^n m_i \right)l_j\cos \theta_j,
\end{equation}
where $g$ is the gravitational acceleration. The sum $\bar{m}_j = \sum_{i=j}^{n} m_i$ appearing in both expressions is the total mass carried by rod $j$, that is, the mass of node $j$ and of all nodes below it. Importantly, the generalized coordinates for the pendulum system are the angles $\boldsymbol{\theta}$, with conjugate momenta $\mathbf{p} = M(\boldsymbol{\theta})\dot{\boldsymbol{\theta}}$.

Since the mass matrix depends on $\boldsymbol{\theta}$, this Hamiltonian is non-separable, which means that methods that learn separable network models for a $\boldsymbol{\theta}$-dependent potential energy term and a $\mathbf{p}$-dependent kinetic energy term, e.g.\ \cite{chen_symplectic_2020, DiPietro-sparse-2020}, cannot represent the Hamiltonian of an $n$-pendulum system. The mass matrix is also dense, because the motion of a node depends on the motion of all nodes above it, which creates a coupling between every pair of nodes in $M$. For a graph neural network that only exchanges information along the rods connecting two neighbor nodes, the number of message passing rounds therefore has to grow with the size of the pendulum for the model to be able to represent the true Hamiltonian. 

\begin{figure}[b]
    \centering
    \includegraphics[width=\linewidth]{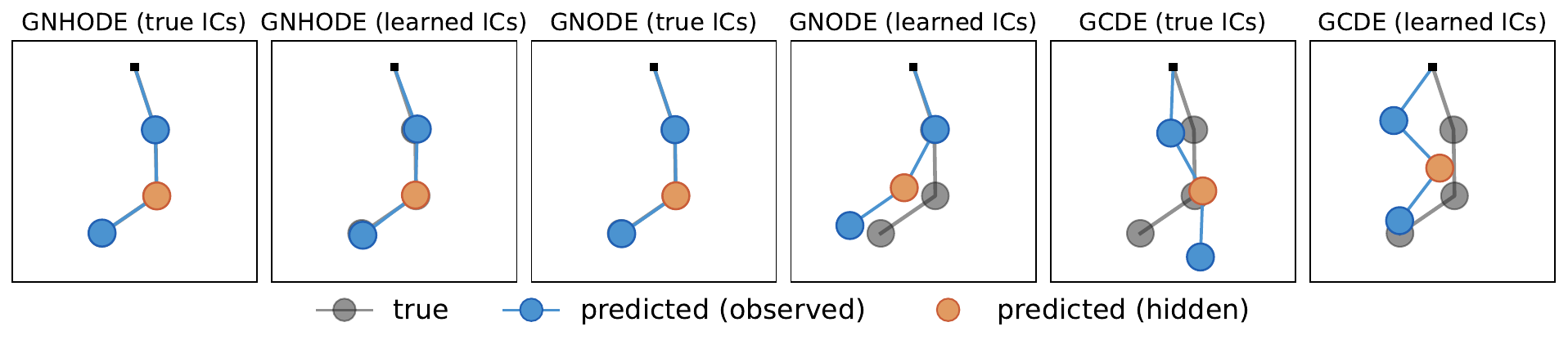}
    \caption{Model predictions of the triple pendulum system at $t=5$ for the GNHODE, GNODE and GCDE models, where each is trained either with true initial conditions or with an additional GNN predicting the initial state of the hidden node.}
    \label{fig:snapshots_triple_pendulum}
\end{figure}

We present two different $n$-pendulum experiments. First, we learn a triple pendulum system where the middle node is hidden, and all nodes have unit mass and all rod lengths $l_j$ are set to 1. The initial angles and angular velocities are sampled independently from uniform distributions, $\theta_i(0) \sim \mathcal{U}(-1.0, 1.0)\,\mathrm{rad}$ and $\dot\theta_i(0) \sim\mathcal{U}(-1.0, 1.0)\,\mathrm{rad/s}$ respectively. The angular velocities are then converted to conjugate momenta. Additional experimental details can be found in Appendix \ref{sec:experimental_details}. 

Second, we explore how well our framework generalizes across varying numbers of nodes, masses and rod lengths, by training on 2-node and 4-node systems and doing inference on pendulums with 2, 3, 4 and 5 nodes. For this experiment, the masses of the nodes and lengths of the rods were sampled randomly from uniform distributions, $m_i \sim \mathcal{U}(0.7, 1.4)$ and $l_i \sim \mathcal{U}(0.7, 1.4)$. The initial angles were sampled from a narrower range than for the triple pendulum experiment, $\theta_i(0) \sim \mathcal{U}(-0.7, 0.7)\,\mathrm{rad}$, but the initial angular velocities were still sampled from $\dot\theta_i(0) \sim\mathcal{U}(-1.0, 1.0)\,\mathrm{rad/s}$. 

In both pendulum experiments, we provide the cumulative mass of each node and all nodes below it, $\bar{m}_j$, as input to the GNHODE model, the GNODE baseline and the initial-condition GNN. This allows the models to distinguish the top of the pendulum from the bottom.

Figure \ref{fig:snapshots_triple_pendulum} presents the snapshots of the model predictions for the triple pendulum system at $t=5$. The errors for this experiment are presented in Table \ref{tab:triple-pendulum-error-table}. Similarly as for the lattice experiments, the errors are the median of the normalized mean squared errors (NMSEs). The initial condition of the trajectories in Figure \ref{fig:snapshots_triple_pendulum} was chosen based on the median error of the GNHODE (learned ICs) model out of 500 random initial conditions. For the GNHODE (learned ICs), GNODE (learned ICs) and GCDE (learned ICs) models, not all of the ten model seeds completed training, because some led to unstable predictions that made the ODE solver crash. For these three methods, the predictions and median errors are therefore based on nine, seven and nine trained models, respectively, instead of ten.

\begin{table}[t]
\centering
\caption{Median NMSEs for the triple-pendulum experiment for the GNHODE, GNODE and GCDE models trained both with and without true initial conditions for the hidden node. The middle node is hidden both during training and testing, and all masses and rod lengths are equal.}
\begin{tabular}{lcccc}
\toprule
& \multicolumn{2}{c}{$t \in [0,1]$} & \multicolumn{2}{c}{$t \in [0,5]$} \\
\cmidrule(lr){2-3} \cmidrule(lr){4-5}
Model & Observed & Unobserved & Observed & Unobserved \\
\midrule
GNHODE (true ICs) & $2.36\mathit{e-}06$ & $3.55\mathit{e-}06$ & $2.44\mathit{e-}05$ & $3.74\mathit{e-}05$ \\
GNHODE (learned ICs) & $2.49\mathit{e-}04$ & $4.44\mathit{e+}00$ & $1.29\mathit{e-}03$ & $4.47\mathit{e+}00$ \\
GNODE (true ICs) & $9.04\mathit{e-}06$ & $1.62\mathit{e-}05$ & $1.52\mathit{e-}04$ & $2.02\mathit{e-}04$ \\
GNODE (learned ICs) & $1.67\mathit{e-}04$ & $3.99\mathit{e-}01$ & $1.34\mathit{e-}03$ & $4.45\mathit{e-}01$ \\
GCDE (true ICs) & $5.38\mathit{e-}01$ & $1.80\mathit{e+}00$ & $1.08\mathit{e+}00$ & $2.07\mathit{e+}00$ \\
GCDE (learned ICs) & $3.28\mathit{e-}01$ & $1.90\mathit{e+}01$ & $1.85\mathit{e+}00$ & $2.69\mathit{e+}01$ \\
\bottomrule
\end{tabular}
\label{tab:triple-pendulum-error-table}
\end{table}

\begin{figure}[tbh]
    \centering
    \includegraphics[width=0.9\linewidth]{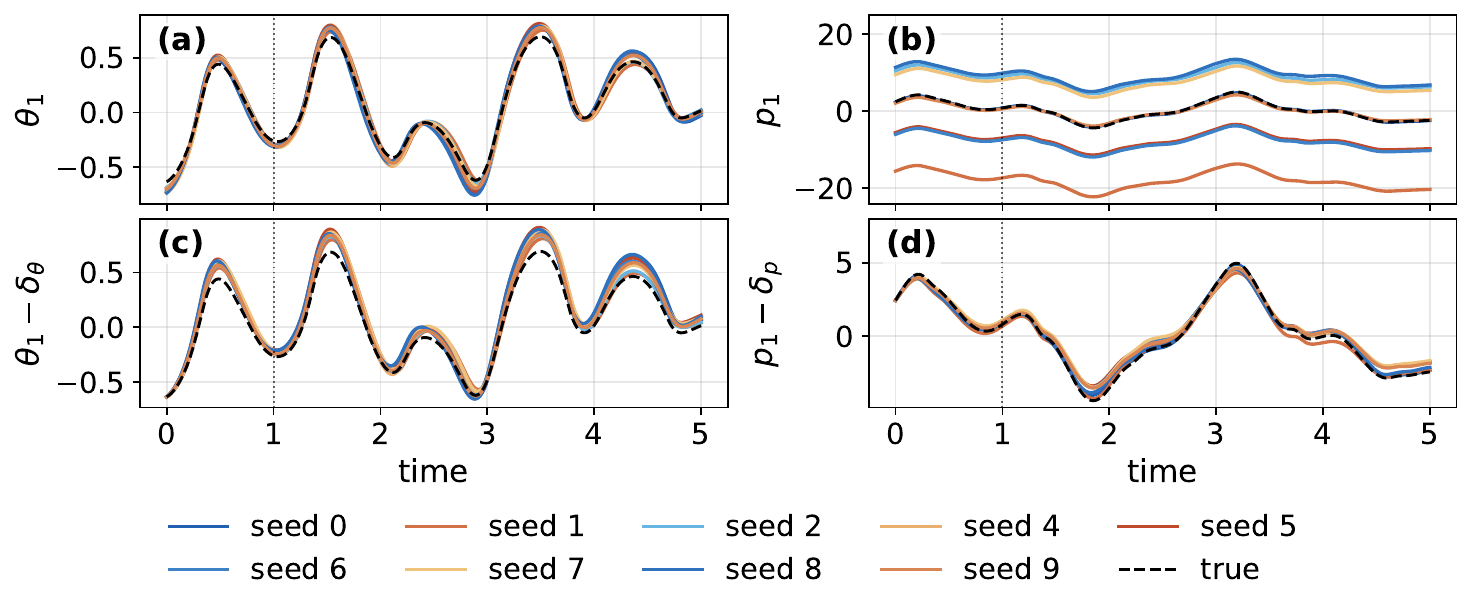}
    \caption{Panels (a) and (b) show the predicted angle $\theta_1$ and conjugate momentum $p_1$, respectively, of the hidden node in the triple pendulum for one test trajectory, for GNHODE with learned initial conditions. Each curve corresponds to a different model seed, and the dashed black curve is the ground truth. Panels (c) and (d) show the same predictions after subtracting the initial offset of each model seed, $\delta_\theta$ and $\delta_p$, from its prediction. These offsets are the difference between the predicted and the true state at $t=0$. Note that the offsets $\delta_\theta$ and $\delta_p$ are different for each seed, and the true curve (dashed black) is not shifted. The vertical dotted line at $t=1$ marks the training horizon.
    }
    \label{fig:triple-pendulum-GNHODE-prediction-offset-comparison}
\end{figure}

For the GNHODE (learned ICs) model, we found that the initial condition model seems to only learn the initial momentum up to a constant shift. Figure \ref{fig:triple-pendulum-GNHODE-prediction-offset-comparison} presents the predicted angles and momenta for the hidden node for the GNHODE (learned ICs) triple pendulum experiments, where panels (a) and (b) give the actual model predictions, while panels (c) and (d) give the model predictions after subtracting the initial condition offset of each model seed. As shown in Appendix \ref{sec:triple-pendulum-model-gradients-GNHODE}, the gradients of the learned Hamiltonian with respect to the learned trajectories match the gradients of the true Hamiltonian with respect to the true trajectory, indicating that the model learns the Hamiltonian dynamics correctly, but only up to a constant momentum offset.

\begin{figure}[th!]
    \centering
    \includegraphics[width=\linewidth]{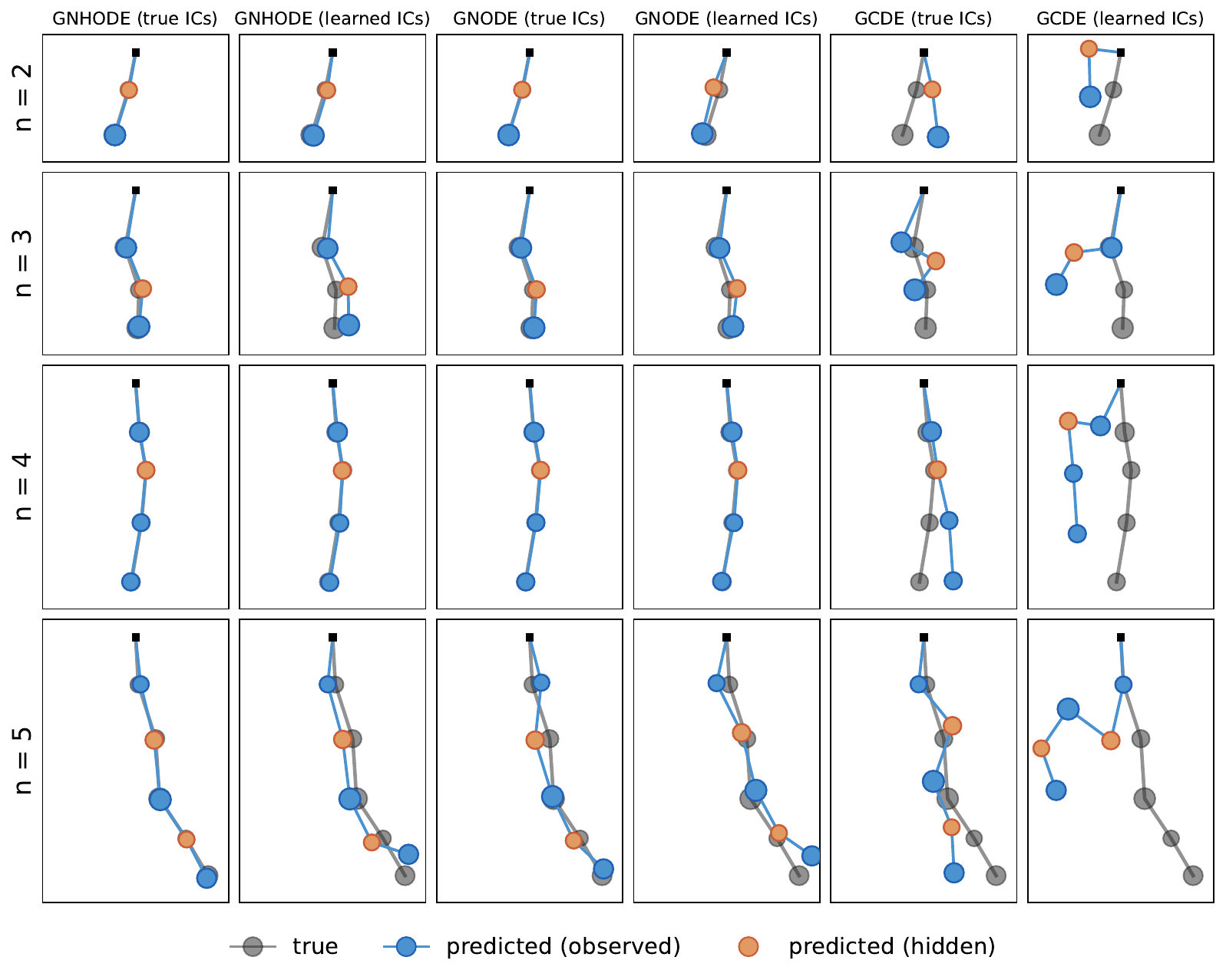}
    \caption{Snapshots of model predictions for the GNHODE, GNODE and GCDE models trained either on true initial conditions or with an initial-condition GNN to learn the initial conditions of the hidden nodes. The snapshots are taken after $t=5$ time units, and the initial condition for each pendulum size is the one corresponding to the median error of the GNHODE (learned ICs) model out of 500 random initial conditions. The models were trained on 2-pendulum data (hiding node 1) and 4-pendulum data (hiding node 2) with varying masses and rod lengths. They are tested on pendulums with 2, 3, 4 and 5 nodes, where we in the 5-pendulum system hide two nodes.} 
    \label{fig:pendulum_size_transfer_snapshot_grid}
\end{figure}

In the pendulum experiment with varying sizes, we experienced a similar problem when learning the initial states of the hidden nodes, where the initial condition model learned a mirrored state for some seeds. We therefore performed a seed screening before training the final models, to identify seeds that gave similar predictions of the hidden initial state. This was done by training 100 different models with different seeds for each of the GNHODE (learned ICs), GNODE (learned ICs) and GCDE (learned ICs) models. These 100 models were trained for 50 epochs, corresponding to the first curriculum stage of a full training run. Then, the 100 models were divided into groups of 10, and within each group, the three seeds that gave most similar predictions for the hidden initial state were identified. Out of the corresponding three models, the one with the smallest mean difference to the other two was selected. The selection process is explained in more detail in Appendix \ref{sec:seed-screening-varying-size-pendulum}. The selected model from each of the 10 groups was then trained as normal, continuing from the second curriculum stage, giving a total of 10 trained models per method. Importantly, no predictions were compared to true data during the seed screening, and no trajectories were rolled out, so the seeds were only chosen based on how different predictions they gave for the hidden state.

\begin{table}[t!]
\centering
\caption{Median of the normalized mean squared errors for the GNHODE, GNODE and GCDE models, each trained either with true initial conditions or with an initial-condition GNN to learn the initial conditions of the hidden nodes. The models are trained on data from 2- and 4-pendulum systems where one node is hidden, and tested on 2-, 3-, 4-, and 5-pendulums, where the 5-pendulum has two hidden nodes. The errors are split into errors on the observed nodes and errors on the unobserved nodes, and are the median of the normalized mean squared errors over the given time horizon. The median is taken across 10 model seeds and 500 test initial conditions per pendulum size. The time horizon $t \in [0,1]$ corresponds to the length of the training window.}
\begin{tabular}{lccccc}
\toprule
& & \multicolumn{2}{c}{$t \in [0,1]$} & \multicolumn{2}{c}{$t \in [0,5]$} \\
\cmidrule(lr){3-4} \cmidrule(lr){5-6}
Model & $n$ & Observed & Hidden & Observed & Hidden \\
\midrule
\multirow{4}{*}{\shortstack[l]{GNHODE\\true ICs}} & $2$ & $7.64\mathit{e-}06$ & $1.39\mathit{e-}05$ & $9.85\mathit{e-}05$ & $1.17\mathit{e-}04$ \\
 & $3$ & $2.03\mathit{e-}04$ & $2.34\mathit{e-}04$ & $3.36\mathit{e-}03$ & $3.18\mathit{e-}03$ \\
 & $4$ & $5.19\mathit{e-}05$ & $7.75\mathit{e-}05$ & $9.63\mathit{e-}04$ & $1.31\mathit{e-}03$ \\
 & $5$ & $1.49\mathit{e-}03$ & $1.84\mathit{e-}03$ & $3.26\mathit{e-}02$ & $4.44\mathit{e-}02$ \\
\midrule
\multirow{4}{*}{\shortstack[l]{GNHODE\\learned ICs}} & $2$ & $5.42\mathit{e-}04$ & $5.65\mathit{e-}02$ & $2.62\mathit{e-}03$ & $6.90\mathit{e-}02$ \\
 & $3$ & $1.30\mathit{e-}02$ & $1.91\mathit{e-}02$ & $7.47\mathit{e-}02$ & $9.28\mathit{e-}02$ \\
 & $4$ & $2.67\mathit{e-}03$ & $1.11\mathit{e-}02$ & $1.71\mathit{e-}02$ & $3.69\mathit{e-}02$ \\
 & $5$ & $9.98\mathit{e-}02$ & $1.91\mathit{e-}01$ & $3.97\mathit{e-}01$ & $5.18\mathit{e-}01$ \\
\midrule
\multirow{4}{*}{\shortstack[l]{GNODE\\true ICs}} & $2$ & $1.76\mathit{e-}05$ & $5.65\mathit{e-}05$ & $3.56\mathit{e-}04$ & $4.33\mathit{e-}04$ \\
 & $3$ & $2.32\mathit{e-}04$ & $1.99\mathit{e-}04$ & $4.03\mathit{e-}03$ & $4.11\mathit{e-}03$ \\
 & $4$ & $1.31\mathit{e-}04$ & $2.99\mathit{e-}04$ & $4.11\mathit{e-}03$ & $5.64\mathit{e-}03$ \\
 & $5$ & $2.60\mathit{e-}03$ & $3.01\mathit{e-}03$ & $8.61\mathit{e-}02$ & $1.08\mathit{e-}01$ \\
\midrule
\multirow{4}{*}{\shortstack[l]{GNODE\\learned ICs}} & $2$ & $3.84\mathit{e-}04$ & $1.95\mathit{e-}01$ & $3.72\mathit{e-}03$ & $1.87\mathit{e-}01$ \\
 & $3$ & $1.29\mathit{e-}02$ & $2.70\mathit{e-}02$ & $6.74\mathit{e-}02$ & $8.03\mathit{e-}02$ \\
 & $4$ & $1.81\mathit{e-}03$ & $3.04\mathit{e-}02$ & $3.00\mathit{e-}02$ & $7.80\mathit{e-}02$ \\
 & $5$ & $1.08\mathit{e-}01$ & $2.39\mathit{e-}01$ & $4.56\mathit{e-}01$ & $5.79\mathit{e-}01$ \\
\midrule
\multirow{4}{*}{\shortstack[l]{GCDE\\true ICs}} & $2$ & $3.93\mathit{e-}01$ & $5.87\mathit{e-}01$ & $9.34\mathit{e-}01$ & $1.09\mathit{e+}00$ \\
 & $3$ & $8.52\mathit{e-}01$ & $5.61\mathit{e-}01$ & $1.13\mathit{e+}00$ & $1.20\mathit{e+}00$ \\
 & $4$ & $8.48\mathit{e-}01$ & $6.74\mathit{e-}01$ & $1.03\mathit{e+}00$ & $1.08\mathit{e+}00$ \\
 & $5$ & $8.21\mathit{e-}01$ & $8.30\mathit{e-}01$ & $1.31\mathit{e+}00$ & $1.31\mathit{e+}00$ \\
\midrule
\multirow{4}{*}{\shortstack[l]{GCDE\\learned ICs}} & $2$ & $6.84\mathit{e-}02$ & $8.53\mathit{e+}01$ & $1.34\mathit{e+}00$ & $7.48\mathit{e+}01$ \\
 & $3$ & $1.37\mathit{e+}00$ & $1.18\mathit{e+}02$ & $3.03\mathit{e+}00$ & $1.20\mathit{e+}02$ \\
 & $4$ & $4.27\mathit{e-}01$ & $1.05\mathit{e+}02$ & $2.66\mathit{e+}00$ & $9.84\mathit{e+}01$ \\
 & $5$ & $9.91\mathit{e-}01$ & $6.94\mathit{e+}01$ & $6.84\mathit{e+}00$ & $6.15\mathit{e+}01$ \\
\bottomrule
\end{tabular}
\label{tab:pendulum-size-table}
\end{table}
Figure \ref{fig:pendulum_size_transfer_snapshot_grid} presents the snapshots after $t=5$ time units for the experiment with varying pendulum sizes, where the models have been trained on data from a 2-node pendulum and a 4-node pendulum, and tested on 2-, 3-, 4- and 5-node pendulums. The sizes of the masses and rod lengths in the figure are scaled to match the sampled values. The initial conditions of the pendulums in the figure are chosen based on which gave the median error for the GNHODE (learned ICs) model out of 500 random test initial conditions per size. The prediction errors for this experiment are presented in Table \ref{tab:pendulum-size-table}.

\section{Discussion and future work}
\label{sec:discussion}
The results in Section \ref{sec:results} show that our GNHODE framework can learn various dynamical systems where one or more nodes are never observed, and that the graph structure allows extrapolation across both the number of total nodes, number of hidden nodes, and different geometries. Our results also indicate that incorporating physical constraints improves the stability and long-horizon accuracy compared to the baseline models. The GNODE baseline models give predictions that are comparable to those of our GNHODE models for short rollouts, but for longer time horizons the difference between the models with and without Hamiltonian structure becomes clearer.

A fundamental challenge when learning partially observed systems is that the initial state of the hidden nodes cannot, in general, be uniquely determined from a history of observed states.
In the mass--spring lattice experiments, this was accounted for by adding a prior guess for the initial position and letting the initial condition network learn a correction to this prior rather than the full initial state from scratch. This was done by using the rest position of each hidden node and shifting it by the average displacement of its observed neighbors. The momentum prior was set to zero. However, for the pendulum experiments it is not that simple, because the initial angle of a node is not related to the angles of its neighbor nodes in the same way. This leaves some freedom in the hidden coordinates, since the initial-condition GNN is never supervised directly and this model is trained jointly with the GNHODE model. In the triple pendulum experiments, this resulted in a constant offset in the momentum of the hidden node. In theory, this type of offset could have appeared both in the angles $\boldsymbol{\theta}$ and conjugate momenta $\mathbf{p}$, as discussed in Section \ref{sec:identifiability}. The likely reason why we only observe an offset in $\mathbf{p}$ is that the momentum coordinates only enter the GNHODE model in one place, through the node encoder, while the angle coordinates enter several places, both in the node encoder as $\sin(\theta_i)$ and $\cos(\theta_i)$ and in the edge encoder as the relative angle between the two neighbor nodes, also there wrapped to $\sin(\theta_i - \theta_j)$ and $\cos(\theta_i - \theta_j)$. An angle offset would then have to be learned consistently through all these operations. 

For the triple pendulum, the reported errors for the unobserved node in Table \ref{tab:triple-pendulum-error-table} include both the prediction errors from the model and the momentum offsets. The errors for the observed nodes are unaffected by this coordinate transformation. We did not observe similar offsets for the baseline models, although these models in principle have more freedom in the hidden coordinates. For GNHODE, a potential solution to the momentum offset could be to constrain the Hamiltonian itself, for example by requiring the learned kinetic energy to be quadratic in the momenta. However, this would still allow other coordinate transformations, such as the mirroring observed for some model seeds in the varying size pendulum experiments. In these experiments, we therefore screened the model seeds to identify those that gave similar predictions of the hidden initial state, as explained in Section \ref{sec:results-n-pendulum}. Since the screening does not use the true hidden states, this approach could also be useful in other settings where different model seeds learn different coordinate transformations.

In all experiments, we use the explicit adaptive Runge--Kutta integrator \texttt{Tsit5} \cite{tsitouras_rungekutta_2011} both for training and inference. For Hamiltonian neural networks, it is quite common to use symplectic integrators that preserve the phase-space structure and keep the energy error bounded, but in our training setting we find explicit adaptive step-size solvers better suited. The computational demand of using a rollout-based training procedure is high, and explicit solvers are therefore preferred since an implicit solver would require solving a system of nonlinear equations at each time step. The St\"ormer--Verlet method \cite{hairer_geometric_2006} is a common example of a symplectic integrator that is explicit for separable Hamiltonians, but becomes implicit for the $n$-pendulum system.  A further difficulty with symplectic integrators is that standard adaptive step-size control generally destroys symplecticity \cite{skeel_does_1992}. For complex dynamics, the stiffness of the learned system can vary considerably during training, and even with an adaptive step-size solver, a few of our training runs became so unstable that they failed to complete and were not included in the results. With a fixed step size, ensuring stability throughout training could therefore require a prohibitively small step size, increasing the computational demand further. Regarding energy conservation, the learned Hamiltonian is conserved along exact solutions of the learned system by construction, and this property does not depend on the choice of solver. During inference, the tolerance of the solver might affect energy drift over time, but as shown in Appendix \ref{sec:triple-pendulum-solver-sensitivity}, tightening the solver tolerances had little effect on the prediction errors in the triple-pendulum experiments.

In the pendulum experiment with varying sizes, a potential limitation is that a fixed number of message-passing rounds  $L$ limits how far information can travel between the nodes. In the true Hamiltonian, the motion of each node depends on all other nodes, meaning that to represent all terms in the Hamiltonian, $L$ would have to grow with the number of nodes. In our size-transfer experiment, only three rounds of message passing were used both during training and inference. For the baseline models, the time derivatives of each node are predicted directly, meaning that the motion of a node can only depend on nodes that are at most $L$ steps away. For the GNHODE model, the total energy is a sum of energy contributions from all nodes and edges, and each contribution depends on all nodes within $L$ steps on either side. When the total energy is differentiated to get the equations of motion for the bottom node, it can therefore depend on nodes that are up to $2L$ steps away. For the 5-node pendulum, this means that the coupling term between the top and the bottom node can be represented by the GNHODE model, but not by the baselines.

For future work, one interesting direction would be to explore how the freedom of the hidden initial state can be reduced, in order to avoid coordinate transformations such as constant offsets. As suggested above, this could be done by constraining the Hamiltonian itself, or by constructing priors for the hidden initial state that do not depend on the geometry of the system. Another direction could be to limit the amount of information assumed to be known, for example by inferring the structure of the graph from data. Moradi et al.\ \cite{moradi_port-hamiltonian_2026} have recently combined initial-state estimation with port-Hamiltonian neural networks to learn dynamical systems from input–output data. An interesting extension of our work could be to incorporate port- or pseudo-Hamiltonian \cite{eidnes_pseudo-hamiltonian_2023} structure into the GNHODE framework to learn systems with dissipation and external forces. Lastly, it would be interesting to combine the GNHODE approach with probabilistic models to quantify the uncertainty of both the inferred initial state and the predicted trajectories. Both of these extensions would bring the framework closer to real-world applicability.

\section{Conclusion}

In this paper, we introduced graph neural Hamiltonian ordinary differential equations (GNHODE), as an extension of the NHODE framework \cite{meltzer_learning_2026} for partially observed Hamiltonian systems. The method combines a Hamiltonian graph neural network with a rollout-based training procedure, allowing the loss to be defined over observed dimensions only. The initial state of the hidden nodes is either known or learned with a separate initial-condition GNN from a short history of the trajectories of the observed nodes. We evaluated the GNHODE framework on systems of increasing complexity, from nonlinear mass–spring lattices in two and three dimensions to the chaotic $n$-pendulum system, and showed that the model learns the dynamics of the full system from data on the observed nodes alone. We also showed that the trained models can be applied to systems of different geometry, number of nodes and number of hidden nodes, which was one of the most important motivations for extending NHODE to graph neural networks.

Compared with graph models without Hamiltonian structure, we found that GNHODE gave similar accuracy over short time horizons, and improved accuracy and stability over longer time horizons, especially for the mass--spring systems. Our results confirm that inferring the initial state of the hidden nodes is an important source of error, and that in general, this state cannot be uniquely determined from a short history of the trajectories of the observed nodes. Even with the Hamiltonian structure imposed by GNHODE, different combinations of hidden initial states and learned Hamiltonians can give rise to identical trajectories of the observed nodes.

\section{Code availability}

The code is available at the GitHub repository \url{https://github.com/sunnivameltzer/gnhode}, and has also been archived at \cite{meltzer-graph-2026-zenodo}.

\section{Data availability}

Training data are generated by running the code with the seeds given in the configuration files. For reproducibility, all the trained models used to generate the results in this paper have also been made available at \cite{meltzer-graph-2026-zenodo}.

\section{Author contributions}

S.M. contributed to the conceptualization, methodology, investigation, software, visualization and writing – original draft. S.E. and A.J.S. contributed to the conceptualization, methodology, supervision, funding acquisition and writing – review and editing.

\section{Acknowledgments}

All authors acknowledge support from the Research Council of Norway, through the projects MMSIML (project no. 346003) and PhysML (project no. 338779).

\section{Competing interests}

The authors declare no competing interests.

\appendix

\section{Experimental details}
\label{sec:experimental_details}

Table \ref{tab:experimental_details} shows the experimental details for the four different experiments (2D mass--spring lattice, 3D mass--spring lattice, triple pendulum and varying size pendulum). For all experiments, the training trajectories were generated with the adaptive step size solver \texttt{Tsit5} with \texttt{rtol} = \texttt{atol} = $10^{-9}$, and the length of all training trajectories was set to 1 time unit with 101 time points ($\delta t = 0.01$). The train/validation split was 85\%/15\% for all experiments.

During training, a learning rate schedule was used where the learning rate was multiplied by 0.95 every 10 epochs. The initial learning rates are given in Table \ref{tab:experimental_details}. All experiments used a batch size of 64, and all experiments used a curriculum training procedure, where the models were trained on fractions (0.5, 0.75, 1.0) of the full trajectory, over 50, 150 and 300 epochs, respectively. The Adam optimizer was used for all experiments. When rolling out the trajectories during training, the \texttt{Tsit5} solver was used with \texttt{rtol} = $10^{-3}$ and \texttt{atol} = $10^{-5}$. 

\begin{table}[th!]
\centering
\caption{Data generation, training settings and model architecture settings for the four experiments. Entries spanning several columns are shared by those experiments. For the triple pendulum, each trajectory was simulated for 5 time units, and three non-overlapping windows of 1 time unit, starting after $t = 1$, were drawn from each trajectory for training. For the model architectures, the given number of hidden layers and latent dimension are equal for all MLPs within a graph model (node/edge encoders, processing step and node/edge decoders).}
\label{tab:experimental_details}
\small
\begin{tabular}{@{}lcccc@{}}
\toprule
 & \multicolumn{2}{c}{Mass--spring lattice} & \multicolumn{2}{c}{$n$-pendulum} \\
\cmidrule(lr){2-3} \cmidrule(l){4-5}
 & 2D & 3D & Triple & Varying size \\
\midrule
\multicolumn{5}{@{}l}{\textit{Data}} \\
Training systems            & 12 geometries & 13 geometries & $n = 3$ & $n \in \{2, 4\}$ \\
Nodes in training systems   & 9--36 & 27--64 & 3 & 2, 4 \\
Training samples per geometry     & 2000 & 2000 & 15\,000 & 15\,000 \\
Test systems                & 8 geometries & 7 geometries & $n = 3$ & $n \in \{2,3,4,5\}$ \\
Nodes in test systems       & 9--64 & 27--125 & 3 & 2--5 \\
Test samples per geometry & 100 & 100 & 500 & 500 \\
Hidden nodes                & 15\,\% (interior) & 10\,\% (interior) & middle node & one node \\
Masses $m_i$                & 1 & 1 & 1 & $\mathcal{U}(0.7, 1.4)$ \\
Spring constant $k$, nonlinearity $\beta$ & 10, 1 & 10, 1 & -- & -- \\
Rod lengths $l_i$           & -- & -- & 1 & $\mathcal{U}(0.7, 1.4)$ \\
Initial positions / angles  & \multicolumn{2}{c}{rest position $+\,\mathcal{N}(0, 0.1^2)$} & $\mathcal{U}(-1, 1)$ rad & $\mathcal{U}(-0.7, 0.7)$ rad \\
Initial momenta / velocities & \multicolumn{2}{c}{$p \sim \mathcal{U}(-0.3, 0.3)$} & \multicolumn{2}{c}{$\dot\theta \sim \mathcal{U}(-1, 1)$ rad/s} \\
\midrule
\multicolumn{5}{@{}l}{\textit{Training}} \\
Initial learning rate       & $10^{-3}$ & $10^{-3}$ & $10^{-3}$ & $5 \cdot 10^{-4}$ \\
Gradient clipping (global norm) & 10 & 10 & 2 & 2 \\
History length $K$          & 40 & 40 & 20 & 20 \\
Prior for hidden initial state & yes & yes & no & no \\
Training seeds per method   & 10 & 10 & 10 & 10 \\
\midrule
\multicolumn{5}{@{}l}{\textit{GNHODE and GNODE}} \\
Latent dimension            & 64 & 64 & 128 & 128 \\
Hidden layers per MLP       & 2 & 2 & 2 & 2 \\
Message passing rounds, GNHODE & 0 & 0 & 2 & 3 \\
Message passing rounds, GNODE  & 1 & 1 & 2 & 3 \\
\midrule
\multicolumn{5}{@{}l}{\textit{GCDE}} \\
Graph convolution layers    & 3 & 3 & 3 & 3 \\
Latent dimension            & 16 & 16 & 16 & 16 \\
\midrule
\multicolumn{5}{@{}l}{\textit{Initial-condition GNN}} \\
Latent dimension            & 64 & 64 & 128 & 128 \\
Hidden layers per MLP       & 2 & 2 & 2 & 2 \\
Message passing rounds      & 2 & 2 & 2 & 3 \\
\bottomrule
\end{tabular}
\end{table}

The table also gives the details of the different model architectures. The GNODE baseline has the same architecture as GNHODE apart from the readout, and these are therefore grouped together. The GNHODE, GNODE and GCDE models use a \texttt{softplus} activation function, while the initial condition model uses a \texttt{tanh} activation function. The initial condition model uses layer normalization for all experiments.

\section{Triple pendulum model gradients for GNHODE}
\label{sec:triple-pendulum-model-gradients-GNHODE}

\begin{figure}[tbh]
    \centering
    \includegraphics[width=\linewidth]{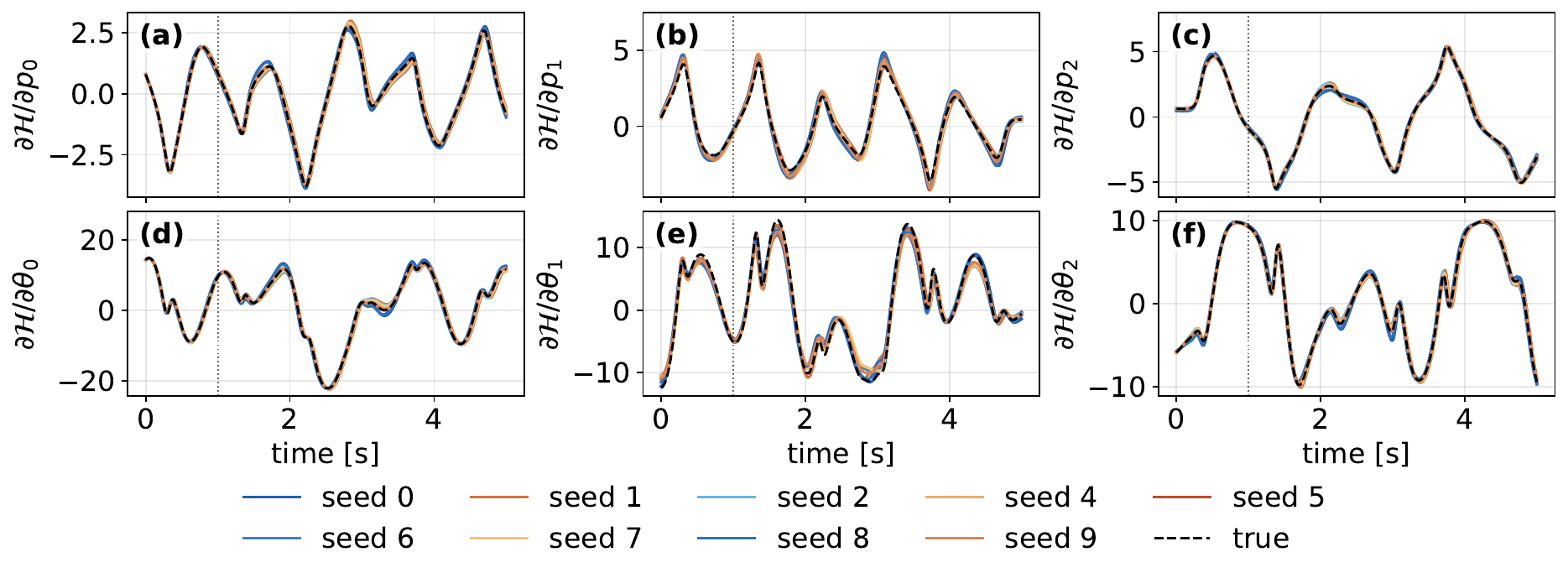}
    \caption{Derivatives of the learned Hamiltonian for each node in the triple pendulum experiments. Panels (a), (b) and (c) show the gradients of the learned Hamiltonian with respect to the learned momentum trajectories for the nine different model seeds, compared with the derivative of the true Hamiltonian with respect to the true momentum (dashed black curve). Panels (d), (e) and (f) show the gradients of the learned Hamiltonian with respect to the learned angles for the same nine seeds, compared with the derivative of the true Hamiltonian with respect to the true angles.}
    \label{fig:triple-pendulum-model-gradients-GNHODE}
\end{figure}

Figure \ref{fig:triple-pendulum-model-gradients-GNHODE} shows the gradients of the learned Hamiltonian for the GNHODE model evaluated on the learned system for nine different model seeds, compared to the gradients of the true Hamiltonian evaluated on the true trajectories. The figure shows that the models have learned the dynamics of the system, but as discussed in Section  \ref{sec:identifiability}, this does not guarantee that the trajectories of $\boldsymbol{\theta}$ and $\mathbf{p}$ for the true and learned systems overlap.

\section{Seed screening for varying size pendulum}
\label{sec:seed-screening-varying-size-pendulum}

\begin{figure}[tbh]
    \centering
    \includegraphics[width=\linewidth]{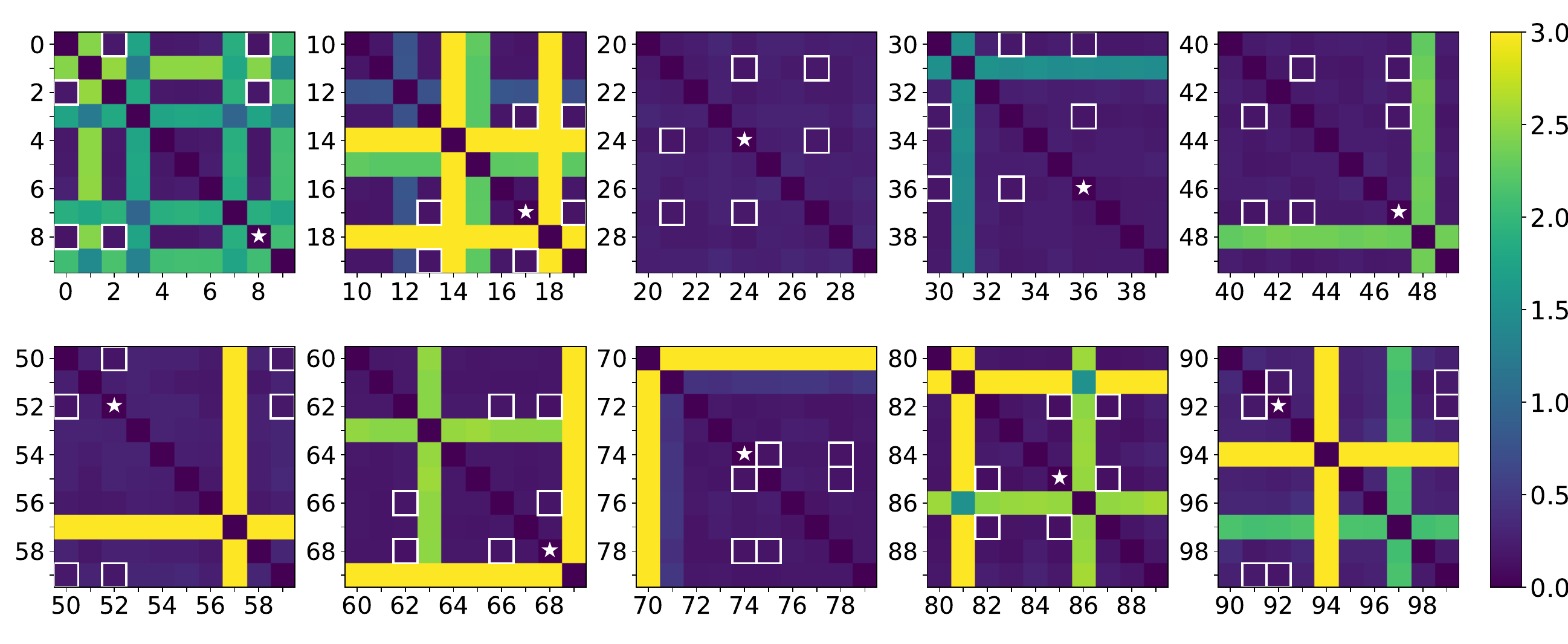}
    \caption{Seed screening for GNHODE (learned ICs). The model was initialized with 100 different seeds, and trained for 50 epochs on a full dataset (see Table \ref{tab:experimental_details}), corresponding to the first curriculum stage. Then, the seeds were divided into groups of 10, and an algorithm was used to identify how different the predictions from the initial-condition GNNs were on average for 500 test samples. The colors in the figure reflect the magnitude of the pairwise differences between the model seed predictions. Within each group of 10, the three seeds that gave most similar predictions were identified (white boxes), and of these, the seed marked with a star is the one that is most similar to the other two. There were a few outliers that also gave higher scores than 3, but the color bar is capped at 3 to improve readability in the regions that are of interest in the figure. For the GNHODE (learned ICs) model, the final seeds used to train the models in Section \ref{sec:results-n-pendulum} are 8, 17, 24, 36, 47, 52, 68, 74, 85 and 92.}
    \label{fig:gnhode-seed-screening-varying-size-pendulum}
\end{figure}

Figure \ref{fig:gnhode-seed-screening-varying-size-pendulum} shows the pairwise differences between the 100 different seeds of the GNHODE model (learned ICs) after the seed screening (first curriculum stage) in the varying size pendulum experiment, and which seeds were selected. Each of the 10 panels shows a group of 10 seeds (0--9, 10--19, ..., 90--99), and each colored square inside a panel reflects how different the predictions of two model seeds are. The diagonal of all panels is zero, since it compares the prediction of a model seed with itself. The difference between two seeds $a$ and $b$ is calculated as a root mean square difference between the hidden initial state predicted by the initial-condition GNNs for $N=500$ test initial conditions for each of the $S=4$ different pendulum sizes (2, 3, 4 and 5), 
\begin{equation}
    D_{ab} = \sqrt{\frac{1}{S}\sum_{s=1}^S\frac{1}{NC}\sum_{i=1}^N\sum_{c=1}^C\left(\frac{x^{(a)}_{s,i,c} - x^{(b)}_{s,i,c}}{\sigma_{s,c}}\right)^{2}},
\end{equation}
where $C=2$ are the two coordinates $\theta$ and $p$, and the angles are mapped to $(-\pi, \pi]$. Since angles and momenta have different magnitudes, the difference is normalized by the standard deviation $\sigma_{s,c}$ of the predictions over all 500 test initial conditions for each pendulum size $s$ and coordinate $c$, averaged over the seeds $k$ in the group of 10 being compared,
\begin{equation*}
    \sigma_{s,c} = \underset{\text{seeds } k}{\operatorname{mean}} \Big[\, \underset{i}{\operatorname{std}}\; x^{(k)}_{s,i,c} \Big].
\end{equation*}
Note that if two seeds give predictions that are mirror images of each other, $x^{(b)}_{s,i,c} = -x^{(a)}_{s,i,c}$, then
\begin{equation*}
    \left(\frac{x^{(a)}_{s,i,c} - x^{(b)}_{s,i,c}}{\sigma_{s,c}}\right)^{2}
    = \frac{4\,\big(x^{(a)}_{s,i,c}\big)^{2}}{\sigma_{s,c}^{2}} ,
\end{equation*}
and since the average of $\big(x^{(a)}_{s,i,c}\big)^{2}$ over the test systems is approximately $\sigma_{s,c}^{2}$, the average squared difference is approximately 4, which gives $D_{ab} \approx 2$. Identical predictions give $D_{ab} = 0$. 

Within each panel of the 10 panels in Figure \ref{fig:gnhode-seed-screening-varying-size-pendulum}, the white boxes indicate the three seeds with the smallest pairwise difference, and of these three, the one with the smallest mean difference to the other two is marked with a white star.

\section{Triple pendulum sensitivity to solver tolerance}
\label{sec:triple-pendulum-solver-sensitivity}

Table \ref{tab:triple-pendulum-solver-sensitivity} shows the median of the NMSEs of the triple pendulum model predictions over observed and unobserved nodes with two different solver tolerances, $\mathtt{rtol}=10^{-5}$ and $\mathtt{rtol}=10^{-8}$. In both cases, the absolute tolerance is two orders of magnitude smaller than the relative tolerance. The reference trajectories are computed with both relative and absolute tolerances of $10^{-9}$. The reported values are the NMSEs averaged over the time window $t \in [0, 5]$, with the median taken across all model seeds and test trajectories. The table shows that the prediction errors are not significantly changed by using a tolerance three orders of magnitude smaller, indicating that the numerical accuracy of the solver is not the limiting factor for the accuracy of the model predictions.

\begin{table}[tbh]
\centering
\caption{Median of the normalized mean squared errors for the GNHODE, GNODE and GCDE models trained either with true or learned initial conditions, split into observed and unobserved nodes. The table compares two different solver tolerances used during inference, where the absolute tolerance is two orders of magnitude lower than the relative tolerances given in the table.}
\begin{tabular}{lcccc}
\toprule
& \multicolumn{2}{c}{Observed} & \multicolumn{2}{c}{Unobserved} \\
\cmidrule(lr){2-3} \cmidrule(lr){4-5}
Model & $\mathtt{rtol}=10^{-5}$ & $\mathtt{rtol}=10^{-8}$ & $\mathtt{rtol}=10^{-5}$ & $\mathtt{rtol}=10^{-8}$ \\
\midrule
GNHODE (true ICs) & $2.44\mathit{e-}05$ & $2.44\mathit{e-}05$ & $3.74\mathit{e-}05$ & $3.75\mathit{e-}05$  \\
GNHODE (learned ICs) & $1.29\mathit{e-}03$ & $1.29\mathit{e-}03$ & $4.47\mathit{e+}00$ & $4.47\mathit{e+}00$  \\
GNODE (true ICs) & $1.52\mathit{e-}04$ & $1.52\mathit{e-}04$ & $2.02\mathit{e-}04$ & $2.02\mathit{e-}04$  \\
GNODE (learned ICs) & $1.34\mathit{e-}03$ & $1.34\mathit{e-}03$ & $4.45\mathit{e-}01$ & $4.45\mathit{e-}01$  \\
GCDE (true ICs) & $1.08\mathit{e+}00$ & $1.08\mathit{e+}00$ & $2.07\mathit{e+}00$ & $2.07\mathit{e+}00$  \\
GCDE (learned ICs) & $1.85\mathit{e+}00$ & $1.85\mathit{e+}00$ & $2.69\mathit{e+}01$ & $2.69\mathit{e+}01$ \\
\bottomrule
\end{tabular}
\label{tab:triple-pendulum-solver-sensitivity}
\end{table}

\printbibliography

\end{document}